\documentclass[10pt,twocolumn,letterpaper]{article}

\usepackage[pagenumbers]{cvpr}

\makeatletter
\providecommand{\supptoclink}[2]{\@ifundefined{hyperref}{#2}{\hyperref[#1]{#2}}}
\makeatother
\newif\ifsupptocfirst \supptocfirsttrue
\newcommand{\suppTOCEntry}[3]{%
  \par
  \begingroup
    \parindent=0pt\relax \parfillskip=0pt\relax
    \leftskip=#3\relax \rightskip=0pt\relax
    \supptoclink{#1}{#2}\nobreak\,{\normalfont\dotfill}\,\pageref{#1}\par
  \endgroup}
\newcommand{\suppTOCSection}[2]{%
  \ifsupptocfirst\supptocfirstfalse\else\vspace{5pt}\fi
  {\bfseries\suppTOCEntry{#1}{#2}{0pt}}}
\newcommand{\suppTOCSubsection}[2]{%
  \suppTOCEntry{#1}{#2}{2em}\vspace{-5pt}}

\newcommand{\paragrapht}[1]{\noindent\textbf{#1}}

\definecolor{cvprblue}{rgb}{0.21,0.49,0.74}
\definecolor{navergreen}{rgb}{0.3,0.65,0.34}
\usepackage[pagebackref,breaklinks,colorlinks,allcolors=cvprblue]{hyperref}
\hypersetup{
    pdftitle={Seoul Drive Model: Turning Real-World Streets into Programmable Driving Worlds},
    pdfauthor={Hyunwook Choi, Jungho Lee, Hyunsung Kim, Dahyun Chung, Geon Yeong Park, Seungryong Kim, Jin-Hwa Kim, Dongyoon Han, Sangdoo Yun}
}

\def\confName{CVPR}
\def\confYear{2027}

\makeatletter
\def\starfootnote{\xdef\@thefnmark{$\star$}\@footnotetext}
\def\daggerfootnote{\xdef\@thefnmark{$\dagger$}\@footnotetext}
\def\ddaggerfootnote{\xdef\@thefnmark{$\ddagger$}\@footnotetext}
\makeatother

\newcommand{\Ours}{Seoul Drive Model\xspace}
\newcommand{\ours}{SDM\xspace}
\title{
\Ours: Turning Real-World Streets into\\Programmable Driving Worlds\vspace{-2mm}
}

\author{{Hyunwook Choi$^{1\star\ddagger}$ \quad
Jungho Lee$^{2\star}$ \quad
Hyunsung Kim$^1$ \quad
Dahyun Chung$^1$ \quad
Geon Yeong Park$^1$\vspace{1mm}} \\
{Seungryong Kim$^1$ \quad
Jin-Hwa Kim$^{2,3\dagger}$ \quad
Dongyoon Han$^{2, 3\dagger}$ \quad
Sangdoo Yun$^{2,3\dagger}$\vspace{-2mm}}\\ \\
\normalsize{$^1$KAIST AI \quad\quad
$^2$NAVER AI Lab \quad\quad
$^3$SNU AIIS\vspace{-4mm}} \\ \\
{ \href{https://seoul-drive-model.github.io}{\normalsize{\textbf{\textcolor{navergreen}{\texttt{https://seoul-drive-model.github.io}}}\vspace{-2mm}}}}
}

\begin{document}

\twocolumn[{%
\renewcommand\twocolumn[1][]{#1}%
\maketitle
\begin{center}
    \centering
    \vspace{-1em}
    \includegraphics[width=\textwidth]{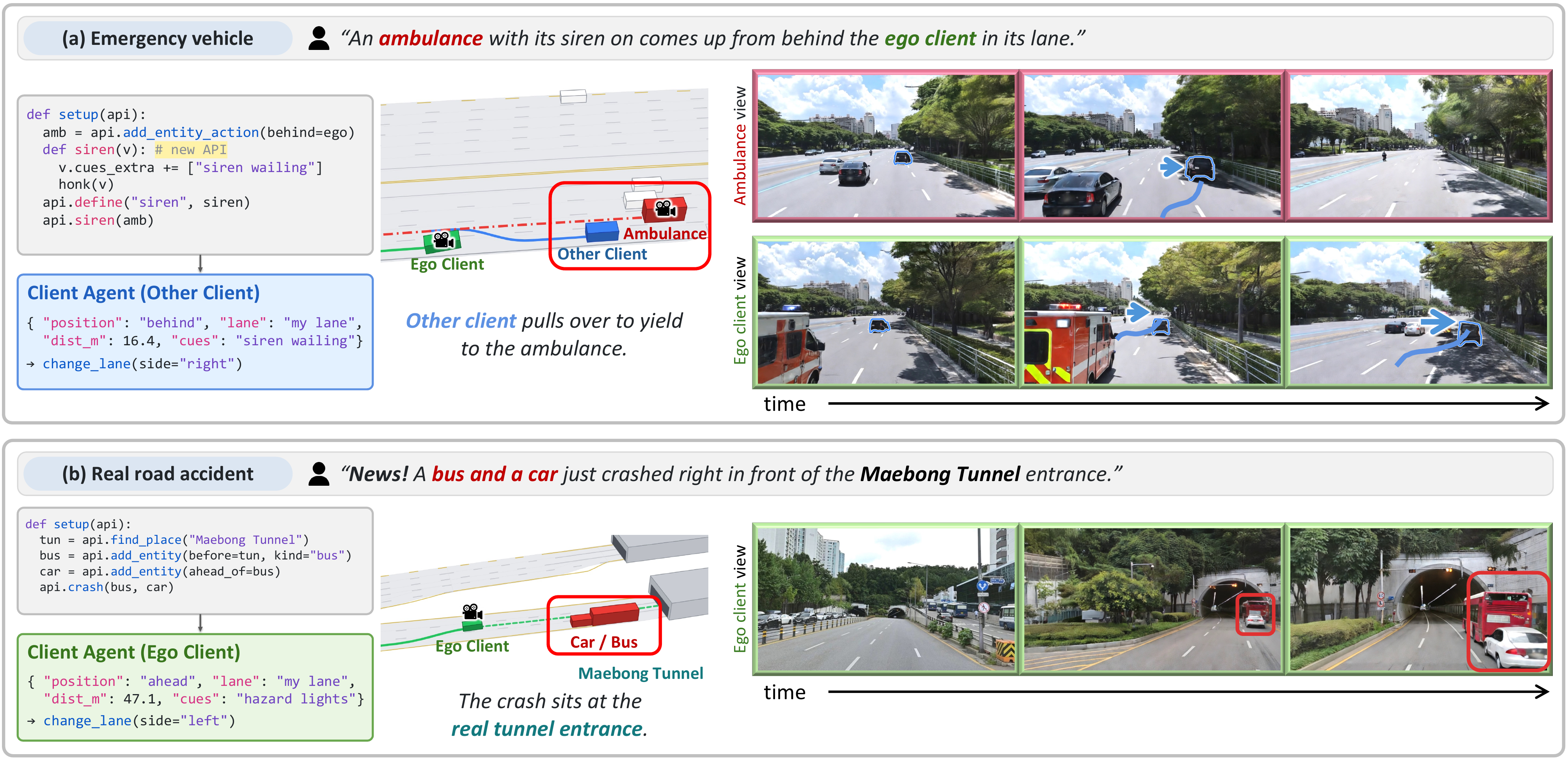}
    \vspace{-15pt}
    \captionof{figure}{
        \textbf{Programmable real-world driving.}
        The server agent translates natural-language requests into executable programs for real-city traffic simulation.
        \textbf{(a)} For an approaching ambulance, the server agent spawns an emergency vehicle and defines a new \texttt{siren} API.
        Client agents react to the siren, and the resulting interactions are rendered from multiple viewpoints.
        \textbf{(b)} For an accident near Maebong Tunnel, the server agent locates the real tunnel entrance through simulator APIs and programs a collision at the real location.
    }
    \label{fig:teaser}
\end{center}

}]

\starfootnote{Equal contribution}
\daggerfootnote{Corresponding authors}
\ddaggerfootnote{Work done during an internship at NAVER AI Lab}

\begin{abstract}
For world models of real cities, grounding has so far covered only appearance, by conditioning video generation on street-view images.
Yet signal changes, traffic flows, and the reactions of drivers to one another never appear in a static street-view image, so these models capture how a city looks but not how its traffic moves.
We present \textbf{\Ours}, a programmable driving world model that grounds both the streets and the traffic of Seoul by coupling a city-scale traffic simulation with video generation.
In a simulation built on lane-level road maps, signal data, and traffic measurements, an LLM server agent turns each natural-language what-if request into an executable program and corrects it based on the simulated outcome, while client agents drive the surrounding vehicles and react only to what they observe.
A video generator conditioned on the simulated state and street-view images renders this world from any vehicle, starting at any moment, and the Consensus Cache stores vehicle and scene appearance so that independently generated views show one consistent world.
Grounding traffic as well as streets turns a world model into a tool for what-if questions about a real city, such as how drivers would make way for an approaching ambulance.
\end{abstract}

\section{Introduction}

Video world models simulate the physical world by generating future visual observations conditioned on images, text, and actions~\cite{cosmos3,genie3,matrixgame}.
To simulate a specific place rather than an imagined one, recent work conditions these models on street-view images of real cities~\cite{streetscapes,swm,cityrag}.
However, these models reproduce only how a city looks, not how its traffic moves.
Signal changes, vehicle flows, and driver reactions to one another never appear in static street-view images.
As a result, such models generate only visually plausible traffic and cannot simulate how traffic on a real street would respond.

Grounding traffic demands more than grounding streets.
The traffic must follow the signals and measured traffic volumes of the city, react to events as they unfold, and be visible as video from any vehicle.
Existing driving world models render controllable video from high-definition (HD) maps, 3D boxes, and ego actions~\cite{magicdrive,panacea,gaia2}, some in a closed loop~\cite{drivearena,omnidreams}, but their traffic is replayed from logs or sampled from generic models.
LLM agents can instead decide how vehicles behave, but they script the scene in advance~\cite{chatsim,chatdyn,langdrivectrl} or act only in abstract environments without video~\cite{koma,codrivingllm}.
Traffic simulators can reproduce the roads, signals, and demand of real cities~\cite{sumo,cityflow,matsim,agentsumo}, but they run predefined scenarios under fixed rules and produce vehicle states, not video.
\textit{What if a world model could show how a real city would react, not just how it looks?}

In this paper, we answer this question with \textbf{\Ours} (\textbf{\ours}), a programmable driving world model that grounds both the streets and the traffic of Seoul.
Beyond generating visually plausible video, \ours simulates how traffic changes under what-if requests: users close a lane for construction or dispatch an ambulance in natural language and watch the traffic respond from any vehicle (\cref{fig:teaser}).
In a traffic simulation built from lane-level road maps, signal data, and traffic measurements of Seoul, LLM agents take two roles.
A server agent acts as a traffic control center: rather than selecting from predefined scenarios, it writes a new executable program for each \textit{what-if request}, executes it in the simulator, and revises it through self-feedback when the requested event does not occur.
To let surrounding vehicles respond to the resulting changes in traffic, we equip individual vehicles with LLM client agents that independently decide whether to yield, change lanes, or brake based on local observations, without knowing the original request.
These agents interact through their driving behavior and non-visual cues such as horns and sirens, without requiring the server to explicitly prescribe their responses.
All agents act on one shared world state, which holds the road network, traffic signals, and the states of vehicles and pedestrians.

The simulated world state specifies where traffic participants are and how they move, but not what the real streets look like.
Conversely, street-view images capture the appearance of real streets but not the simulated traffic.
We therefore combine both in a video generator: simulated states are projected into each queried view as spatial controls, while retrieved street-view images provide real-world appearance grounding.
By combining location-grounded street appearances with simulated traffic states, the generator can render observations from any vehicle at any simulation time, without requiring a preceding video.

However, independently generated views of the same simulated world may differ in appearance.
The same vehicle may change color across observations, while street-view references captured at different times may differ in weather and lighting.
To address this, we introduce the \textbf{Consensus Cache}, which maintains shared object and scene appearance references across rendering queries.
Cached vehicle appearances are warped into each queried view using their simulated 3D boxes, while a shared scene frame, observed at another time or from another viewpoint, anchors the scene appearance across independently generated videos.

We evaluate \ours on whether the requested events take place and whether videos from different vehicles and times depict the same world.
Our contributions are summarized as follows:
\begin{itemize}
    \item \textit{Programmable Driving Simulation in a Real City.}
    Agents turn what-if requests into executable programs and drive the vehicles in traffic with real signals and demand.
    \item \textit{Simulated Traffic Rendered on Real Streets.}
    Conditioned on the world state and street-view images, our generator renders the simulated traffic on the real street from any vehicle, starting at any moment.
    \item \textit{One Shared World for Every Observer.}
    The Consensus Cache stores vehicle and scene appearance so that independently generated views show one consistent world.
\end{itemize}

\section{Related work}

\paragrapht{Video world models.}
These models predict future frames conditioned on actions or text, and serve as interactive environments for games~\cite{genie,gamegen,diamond,matrixgame} and as general simulators of the physical world~\cite{cosmos3,genie3}.
Their worlds come from learned priors and do not correspond to any real place.
Streetscapes~\cite{streetscapes}, Seoul World Model~\cite{swm}, and CityRAG~\cite{cityrag} ground the geometry and appearance of the static scene in real cities using street-view images.
Memory mechanisms keep a long video consistent by recalling its earlier frames~\cite{worldmem,contextasmemory,gen3c}, but they do not link independently generated views.
We add what street-view images lack: traffic that follows the signals and demand of a city and stays consistent across independently generated views.

\paragrapht{Driving world models.}
Road-scene generators are conditioned on ego actions~\cite{gaia,vista} or structured layouts such as HD maps and 3D boxes~\cite{magicdrive,panacea,drivedreamer,gaia2,unimlvg,dreamforge, horizondrive}.
Closed-loop simulators couple neural sensor simulation or video generation with driving policies~\cite{unisim,drivearena,omnidreams}.
Their traffic is replayed from logged trajectories or controlled by rule-based or learned behavior models~\cite{waymax}, and is not grounded in the signals and demand of a specific city.
Traffic simulators such as SUMO~\cite{sumo}, CityFlow~\cite{cityflow}, and MATSim~\cite{matsim} model city-scale roads and demand but output vehicle states rather than observations.
\ours combines real-city traffic simulation with video generation, allowing simulated traffic to be observed from any vehicle at any time.

\begin{figure*}[t]
    \centering
    \includegraphics[width=\textwidth]{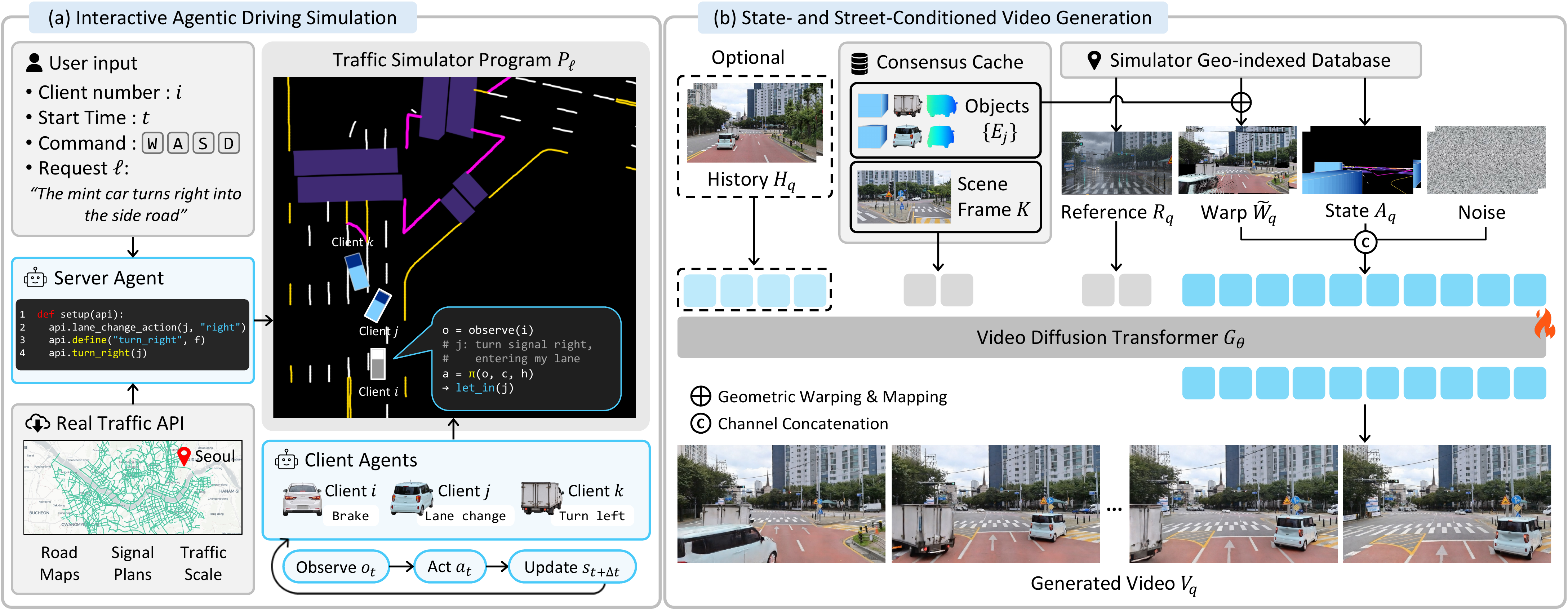}\vspace{-5pt}
    \caption{
        \textbf{Overall pipeline of \ours.}
        (a) \textbf{Interactive programmable driving simulation.}
        Given a natural-language what-if request, the server agent writes an executable program that runs in a traffic simulator, where client agents react to changing traffic conditions and update the shared world state.
        (b) \textbf{State- and street-conditioned video generation.}
        For any queried vehicle and time, the simulated states are rendered, while geographically relevant street-view images are retrieved from a database to provide real-world appearance grounding.
        The video generator combines these conditions with the Consensus Cache to produce videos consistent with the simulated world.
    }
    \label{fig:main_architecture}
\end{figure*}

\paragrapht{Agentic world models.}
LLM agents have been used to simulate social behavior~\cite{generativeagents} and to write executable world models~\cite{worldcoder}.
Recent video world models let a coding agent maintain the world state by writing programs for entity states and rules, and render the resulting state with a video model, mainly in game environments~\cite{pwm,cwm}.
In driving, LLM agents edit scenes or plan the behavior of all actors from a language instruction~\cite{chatsim,chatdyn,langdrivectrl}, plan the ego trajectory on recorded logs~\cite{omnidrive}, drive vehicles cooperatively in abstract environments~\cite{koma,codrivingllm}, or generate scenarios for SUMO~\cite{agentsumo}.
In contrast, \ours generates executable programs for open-ended what-if requests, allowing client agents to independently react to the resulting events in a real-city traffic simulation that can be rendered from arbitrary vehicles and times.

\section{Method}
\label{sec:method}
Simulating what-if scenarios in the real world requires both programming new events and allowing surrounding vehicles to react to them, while making the resulting world observable from different viewpoints and times.
To this end, \ours splits one shared world into what happens and how it looks (\cref{fig:main_architecture}).
What happens is a world state $s_t$ advanced by a programmable traffic simulation of Seoul (\cref{sec:3.1_agent}); how it looks is rendered from $s_t$ by a state-conditioned video generator (\cref{sec:3.2_generator}), with a proposed Consensus Cache keeping object appearance and scene conditions across views (\cref{sec:3.3_cache}).
A rendering query $q=(i,t,T)$ asks for a video of what vehicle $i$ sees from time $t$ for duration $T$.
Generated from $s_{t:t+T}$ and the cache, this video can start at any moment without the preceding video.

\subsection{Interactive programmable driving simulation}

\label{sec:3.1_agent}

\paragrapht{Grounding in a real city.}
The world state $s_t=(\mathcal{G},\sigma_t,\mathcal{X}_t)$ holds a static map $\mathcal{G}$, signal states $\sigma_t$, and the states $\mathcal{X}_t$ of traffic participants, namely vehicles and pedestrians.
$\mathcal{G}$ holds a lane graph from lane-level road maps~\cite{ngii} and the buildings that vehicles cannot drive through~\cite{vworld}, while $\sigma_t$ is set from cooperative intelligent transport system (C-ITS) signal data~\cite{cits}.
Each vehicle state holds a 3D box, speed, and lane, and detected vehicles also carry a text description, \eg, \textit{black sedan}.
A scenario can be initialized either from a predefined simulator scenario or from an existing street-view image.
The vehicles detected in the image~\cite{wilddet3d} initialize $\mathcal{X}_0$ at their 3D poses on the lanes of $\mathcal{G}$, while background traffic is initialized using traffic measurements corresponding to the specified location and time~\cite{topis}.

\paragrapht{Server--client agents.}
Every vehicle follows a set of driving rules for car following, lane changes, and traffic signals.
LLM agents act through these rules in two roles: programming new events beyond predefined scenarios and enabling surrounding vehicles to react without explicitly scripted responses.
The server agent turns a natural-language request $\ell$, given at any time, into a program $P_\ell$ that makes the requested event happen and controls only the vehicles that the event requires.
The driving rules have no rule for reactions such as letting a vehicle in, pulling over, or honking, so client agents choose them from what they observe, without being given $\ell$.
Each client agent drives one vehicle that $P_\ell$ does not control: the ego vehicle, unless the user drives it directly, or a vehicle near the ego vehicle or the event.
All other vehicles follow the driving rules alone.
Each client agent $i$ receives a local observation $o_t^i$ from its pose $p_t^i$,
\begin{equation}
    o_t^i = \mathcal{V}(s_t, p_t^i),
\end{equation}
where $\mathcal{V}$ returns the state of the next traffic signal and the relative position, speed, and lights of nearby vehicles.
When its situation changes (\eg, a cut-in or a stopped car ahead), the agent picks one action,
\begin{equation}
    a_t^i = \pi(o_t^i, c_t^i, h_t^i),
\end{equation}
where $c_t^i$ are the non-visual cues it receives, $h_t^i$ denotes recent actions and their results, and $\pi$ is an LLM that reasons over the changing local situation to select an appropriate response (\eg, yielding, changing lanes, or honking).
Horns and sirens are passed to other agents as events in the simulation, independently of video generation.

\paragrapht{Executable what-if simulation.}
A what-if request can describe any event, so a fixed set of scenario types (\eg, cut-in or overtake) cannot cover it.
The server agent therefore works like a coding agent: it reads $\ell$ with a scene description and writes an executable program $P_\ell$ by composing existing or defining new simulator APIs on top of the simulator engine as needed (\cref{fig:main_architecture}(a)).
These operations allow the agent to query the scene, control vehicles with lane-level or off-lane commands, edit the world (\eg, spawn vehicles, set traffic signals, or define a siren event), and schedule actions over time.
After each run of $P_\ell$ in the simulation, the server agent applies self-feedback.
It reads a text report of the run, with its errors, contacts, and vehicle timeline, and revises the program if the requested event did not happen.

\paragrapht{Simulation step.}
Rather than predicting vehicle motion directly, LLM agents select high-level actions while the simulator handles routine driving dynamics and traffic rules.
The world advances as
\begin{equation}
    s_{t+\Delta t} = \mathcal{F}\left(s_t, \{a_t^i\}_{i\in\mathcal{A}_t}, u_t\right),
\end{equation}
where $\mathcal{A}_t$ is the set of client agents, $u_t$ the controls and edits of $P_\ell$, and $\mathcal{F}$ applies the driving rules.
Client agents and programs set the targets of the driving rules, such as speed or lane; only off-lane commands bypass them, for events outside normal driving (\eg, a collision).

\subsection{State- and street-conditioned video generation}
\label{sec:3.2_generator}

The generator produces a video of a real street with simulated traffic.
Neither source alone suffices: the world state tells where everything is but not what it looks like, and street-view images show the place but not the simulated traffic.
We therefore condition the generator on both.

\paragrapht{State rendering.}
We render the states into the camera of vehicle $i$ as an abstract state video
\begin{equation}
    A_q = \left\{ \Pi\left(s_\tau, p_\tau^i\right) \right\}_{\tau=t}^{t+T},
\end{equation}
where $\Pi$ draws the map and the 3D box of every vehicle and pedestrian from the camera pose $p_\tau^i$, in the format of OmniDreams~\cite{omnidreams}.
Because the world state is simulated rather than recorded, $A_q$ exists for every vehicle at every moment.

\paragrapht{Street referencing.}
The same poses $p_{t:t+T}^i$ give the real places that the video passes, so we retrieve the street-view images captured near them.
As in Seoul World Model~\cite{swm}, we warp these images with depth~\cite{da3} into the camera of vehicle $i$ to obtain a warped street video $W_q$, and also use the unwarped images as references $R_q$ for the details that warping loses.
We mask out dynamic objects with SAM3~\cite{sam3} before warping, so that $W_q$ shows only the static street.

\paragrapht{Video generation.}
The generator $G_\theta$ is a diffusion transformer (DiT)~\cite{cosmos3} that denoises the VAE latents of the video and takes the conditions in two ways: pixel-aligned inputs and context.
$A_q$ and $W_q$ align with the output pixel by pixel, so each is encoded by the VAE and concatenated with the noisy video latents along the channel dimension.
$R_q$ and an optional history $H_q$, the starting image or the last frames of a preceding video, are not aligned and instead join the sequence as clean latents that the video attends to:
\begin{equation}
    V_q = G_\theta\big(\underbrace{A_q,\, W_q}_{\text{aligned}} \;\big|\; \underbrace{R_q,\, H_q}_{\text{context}}\big).
\end{equation}
$A_q$ thus fixes where the road and every participant appear, while $W_q$ and $R_q$ fix how the street looks.
Temporal RoPE~\cite{rope} positions separate the context items: $H_q$ takes the first positions of the video, and the references take a separate range of positions after it, ordered along the route.
Since none of the conditions require an earlier frame and the generator is trained with and without $H_q$, a video can start at any moment or continue a previous one.
These conditions specify neither the appearance of each participant nor the weather and lighting, which can differ across the retrieved images.
The Consensus Cache provides both (\cref{sec:3.3_cache}).

\subsection{Consensus Cache}
\label{sec:3.3_cache}

Rendering the view of any vehicle at any time requires visual consistency without relying on a sequentially generated video history.
Existing memory mechanisms maintain consistency by carrying information from preceding frames~\cite{worldmem,contextasmemory,gen3c}, but independently generated views have no such shared history.
Consequently, the same vehicle may appear differently across views or times, even when both videos depict the same simulated world.
We address this with the proposed Consensus Cache $\mathcal{C}=(\{E_j\},K)$, which stores the appearance $E_j$ of each vehicle and a scene frame $K$ independently of the rendering query.
Different views are then generated from the same visual anchors.

\paragrapht{Box-guided object warping.}
A vehicle is seen through a different camera in each view, but all views share its simulated 3D box: its appearance seen in one view can be warped into any other view using this box.
The first time vehicle $j$ is visible, we segment it~\cite{sam3} and lift its pixels to 3D with depth~\cite{da3}.
Since the estimated depth does not exactly match the 3D box, we adjust its scale and offset so that the lifted points align with the box.
We store these colored 3D points as $E_j$ in box coordinates, a coordinate frame attached to the box.
In every frame $\tau$, the simulation provides the pose $b_\tau^j$ of this box and the pose $p_\tau^i$ of the camera of any vehicle $i$, both in world coordinates.
A point $x\in E_j$ is therefore mapped into the camera of vehicle $i$ by
\begin{equation}
    x \;\mapsto\; \left(p_\tau^i\right)^{-1} b_\tau^j\, x ,
\end{equation}
where $b_\tau^j$ maps $x$ from box to world coordinates and $\left(p_\tau^i\right)^{-1}$ maps it from world to camera coordinates.
We splat the points mapped into the camera of vehicle $i$ over its warped street video $W_q$, which gives $\widetilde{W}_q$.
Every view thus receives the stored appearance of vehicle $j$ in every frame.

\paragrapht{Scene frame.}
Independently generated views share no history $H_q$, and their street-view images can differ in weather and lighting.
The cache therefore stores a scene frame $K$ as a visual anchor common to all views: the starting street-view image or, if a video of the scene was generated earlier, its last frame.
With $K$ given as context at a fixed RoPE position before the video, the generator receives the cache in both ways of \cref{sec:3.2_generator}:
\begin{equation}
    V_q = G_\theta\big(\underbrace{A_q,\, \widetilde{W}_q}_{\text{aligned}} \;\big|\; \underbrace{R_q,\, H_q,\, K}_{\text{context}}\big).
\end{equation}
$K$ is given with its own abstract state, so the generator can link each participant in $K$ to its box in $A_q$.

\paragrapht{Cache-conditioned training.}
To enable independent rendering, we train the generator to treat the scene frame $K$ as another view of the same scene rather than as a preceding video frame.
During training, $K$ is a frame of the same recording, taken shortly before the first frame of the video or after its last frame.
Each $E_j$ is lifted from $K$ or from frames recorded before the video.
The cache thus never contains a frame to be generated, so the generator cannot copy it.

\paragrapht{Rendering across vehicles and time.}
At inference, a query may target any vehicle at any simulation time, even when no first frame exists for that view, because the scene frame $K$ is available to every query.
Vehicles detected in the starting street-view image are cached at the start, and a vehicle that appears later has its appearance generated once and stored as $E_j$ for subsequent views.

\begin{table*}[t]
    \caption{
        \textbf{Comparison on nuScenes-Ref-Bench.}
        Every model is given the first frame, and \ours uses the conditions of both groups.
        Best results are in bold.
    }
    \vspace{-15pt}
    \begin{center}
    \scriptsize
    \tabcolsep=0.16em
            \centering
            \begin{tabular}{@{}l | cc | ccc | cc | ccc | ccc | cc@{}}
                \toprule
                Method & FID$\downarrow$ & FVD$\downarrow$ & PSNR$\uparrow$ & SSIM$\uparrow$ & LPIPS$\downarrow$ & RotErr$\downarrow$ & TransErr$\downarrow$ & LET-APL$\uparrow$ & LET-AP$\uparrow$ & LET-APH$\uparrow$ & F1$\uparrow$ & Cat. Acc.$\uparrow$ & $x$-err.$\downarrow$ & ReID-pair$\uparrow$ & ReID-vsGT$\uparrow$ \\
                \midrule
                \multicolumn{16}{l}{\textcolor{gray}{\textit{HD map / 3D box conditioned}}} \\ [2pt]
                ~~MagicDrive-V2~\cite{magicdrivev2}        & $33.55$ & $261.4$ & $16.25$ & $0.565$ & $0.466$ & $17.39$ & $27.3$ & $0.127$ & $0.228$ & $0.197$ & $0.437$ & $0.631$ & $0.927$ & $0.701$ & $0.546$ \\ [1pt]
                ~~OpenDWM~\cite{opendwm}                   & $66.28$ & $533.2$ & $15.71$ & $0.557$ & $0.557$ & $9.57$ & $12.2$ & $0.025$ & $0.046$ & $0.034$ & $0.195$ & $0.574$ & $1.140$ & $0.611$ & $0.366$ \\ [1pt]
                ~~UniMLVG~\cite{unimlvg}                   & $47.34$ & $291.3$ & $16.23$ & $0.545$ & $0.511$ & $3.59$ & $11.4$ & $0.079$ & $0.136$ & $0.110$ & $0.226$ & $0.587$ & $1.047$ & $0.648$ & $0.468$ \\ [1pt]
                ~~OmniDreams~\cite{omnidreams}             & $56.22$ & $404.1$ & $15.24$ & $0.514$ & $0.527$ & $4.71$ & $8.1$ & $0.058$ & $0.101$ & $0.083$ & $0.355$ & $0.633$ & $1.060$ & $0.680$ & $0.494$ \\ [1pt]
                ~~DreamForge-DiT~\cite{dreamforge}         & $38.25$ & $291.1$ & $16.10$ & $0.533$ & $0.492$ & $3.89$ & $10.4$ & $0.003$ & $0.006$ & $0.004$ & $0.316$ & $0.550$ & $1.161$ & $0.646$ & $0.439$ \\ [1pt]
                ~~HorizonDrive~\cite{horizondrive}         & $30.36$ & $205.9$ & $17.04$ & $0.562$ & $0.447$ & $3.40$ & $5.5$ & $\mathbf{0.188}$ & $\mathbf{0.303}$ & $\mathbf{0.244}$ & $0.432$ & $0.605$ & $0.912$ & $0.713$ & $0.589$ \\ [1pt]
                \midrule
                \multicolumn{16}{l}{\textcolor{gray}{\textit{Street-view reference conditioned}}} \\ [2pt]
                ~~Seoul World Model~\cite{swm}             & $43.12$ & $371.9$ & $16.04$ & $0.555$ & $0.427$ & $4.20$ & $7.3$ & $0.004$ & $0.007$ & $0.006$ & $0.486$ & $0.745$ & $0.657$ & $0.656$ & $0.497$ \\ [1pt]
                ~~Lyra 2.0~\cite{lyra2}                    & $40.57$ & $307.0$ & $15.70$ & $0.561$ & $0.500$ & $3.23$ & $6.8$ & $0.012$ & $0.017$ & $0.016$ & $0.230$ & $0.576$ & $1.333$ & $0.672$ & $0.436$ \\ [1pt]
                ~~AlayaWorld-DMD~\cite{alayaworld}         & $40.95$ & $346.0$ & $15.11$ & $0.525$ & $0.541$ & $6.26$ & $27.1$ & $0.006$ & $0.011$ & $0.010$ & $0.296$ & $0.563$ & $1.053$ & $0.662$ & $0.447$ \\ [1pt]
                \midrule
                \ours                      & $\mathbf{19.38}$ & $\mathbf{132.9}$ & $\mathbf{20.90}$ & $\mathbf{0.659}$ & $\mathbf{0.285}$ & $\mathbf{1.39}$ & $\mathbf{3.9}$ & $0.144$ & $0.232$ & $0.202$ & $\mathbf{0.683}$ & $\mathbf{0.853}$ & $\mathbf{0.381}$ & $\mathbf{0.728}$ & $\mathbf{0.630}$ \\ \bottomrule
            \end{tabular}%
        \label{tab:nusc}
    \end{center}\vspace{-10pt}
\end{table*}

\begin{figure*}[t]
    \centering
    \includegraphics[width=\textwidth]{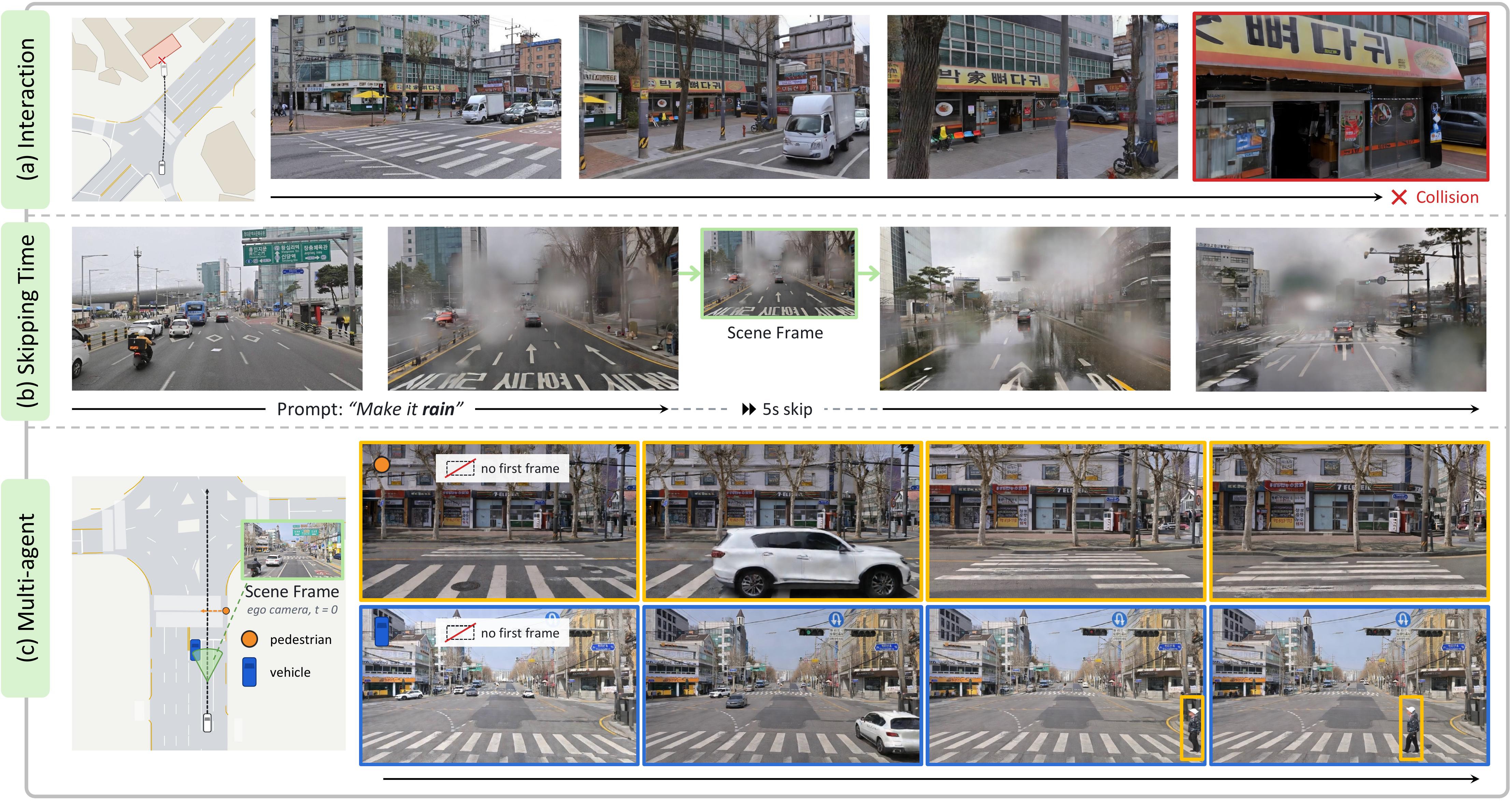}
    \vspace{-15pt}
    \caption{
        \textbf{Qualitative results.}
        Grounded in a real-world city, \ours (a) enables physical interactions with urban structures, (b) maintains scene consistency across time using the Consensus Cache, and (c) preserves object appearances across independently generated views.
    }
    \label{fig:qual}
\end{figure*}

\section{Experiments}
\label{sec:exp}

\subsection{Datasets}
\label{sec:4.1_datasets}

We train the generator on 29{,}222 driving videos from the Seoul street-view dataset and three public datasets, nuScenes~\cite{nuscenes}, Argoverse~2~\cite{argoverse2}, and Waymo~\cite{waymo}.
Each video has 77 frames at 10\,fps and 1280$\times$720, with a caption written by Gemma-4-31B~\cite{gemma4}.
Following Cosmos-Drive-Dreams~\cite{cosmosdrivedreams}, we pair every video with its HD map and 3D boxes, which the public datasets provide, and render its abstract state as in OmniDreams~\cite{omnidreams}.

\paragrapht{Seoul street-view dataset.}
We use the street-view dataset of Seoul World Model~\cite{swm}, with permission for research purposes, and turn its consecutive images into driving videos with an interpolation model that we train.
As in \cref{sec:3.1_agent}, the static map elements come from the lane-level road maps~\cite{ngii}, and the 3D boxes of vehicles and pedestrians come from WildDet3D~\cite{wilddet3d}.
Appendix~\ref{sec:supp_data_real} describes the dataset curation and the interpolation model.

\paragrapht{Simulation data.}
The traffic simulation uses the public data of Seoul: lane-level road maps~\cite{ngii}, buildings~\cite{vworld}, C-ITS signal data~\cite{cits}, and traffic measurements~\cite{topis}, all available to the agents through the world state.

\subsection{Implementation details}
\label{sec:4.2_implementation}

\paragrapht{Model and training setup.}
The generator $G_\theta$ is initialized from Cosmos3-Nano~\cite{cosmos3} and trained for 20K iterations with a learning rate of $5\times10^{-5}$ and a total batch size of 32 across 16 NVIDIA H100 GPUs.
At inference, we use 35 steps with a guidance scale of 7, and continue a video beyond 77 frames from its last 5 frames, given as $H_q$.
The server agent uses Claude Opus~\cite{opus} and the client agents Gemma-4-31B~\cite{gemma4}.
Further details are in Appendix~\ref{sec:supp_impl}.

\begin{table*}[t]
    \caption{
        \textbf{Ablation on nuScenes-Ref-Bench.}
        Top: conditions of the generator (\cref{sec:3.2_generator}), with the first frame given.
        Bottom: the Consensus Cache (\cref{sec:3.3_cache}), without the first frame.
    }
    \vspace{-15pt}
    \begin{center}
            \centering
            \scriptsize
            \tabcolsep=0.25em
            \begin{tabular}{@{}l | cc | ccc | cc | ccc | ccc | cc@{}}
                \toprule
                Variant & FID$\downarrow$ & FVD$\downarrow$ & PSNR$\uparrow$ & SSIM$\uparrow$ & LPIPS$\downarrow$ & RotErr$\downarrow$ & TransErr$\downarrow$ & LET-APL$\uparrow$ & LET-AP$\uparrow$ & LET-APH$\uparrow$ & F1$\uparrow$ & Cat. Acc.$\uparrow$ & $x$-err.$\downarrow$ & ReID-pair$\uparrow$ & ReID-vsGT$\uparrow$ \\
                \midrule
                \multicolumn{16}{l}{\textcolor{gray}{\textit{Generator conditions (first frame given)}}} \\ [2pt]
                ~~\ours (full)        & $\mathbf{19.38}$ & $\mathbf{132.9}$ & $\mathbf{20.90}$ & $\mathbf{0.659}$ & $\mathbf{0.285}$ & $\mathbf{1.39}$ & $\mathbf{3.9}$ & $\mathbf{0.144}$ & $\mathbf{0.232}$ & $\mathbf{0.202}$ & $\mathbf{0.683}$ & $\mathbf{0.853}$ & $\mathbf{0.381}$ & $\mathbf{0.728}$ & $\mathbf{0.630}$ \\ [1pt]
                ~~w/o abstract state  & $24.25$ & $170.6$ & $20.02$ & $0.641$ & $0.314$ & $1.62$ & $4.2$ & $0.017$ & $0.026$ & $0.024$ & $0.592$ & $0.824$ & $0.469$ & $0.705$ & $0.559$ \\ [1pt]
                ~~w/o warp            & $19.62$ & $141.8$ & $19.46$ & $0.621$ & $0.348$ & $1.83$ & $4.5$ & $0.117$ & $0.189$ & $0.167$ & $0.597$ & $0.797$ & $0.600$ & $\mathbf{0.728}$ & $0.614$ \\ [1pt]
                ~~w/o reference       & $24.51$ & $168.5$ & $19.63$ & $0.630$ & $0.366$ & $2.10$ & $6.9$ & $0.125$ & $0.198$ & $0.180$ & $0.504$ & $0.689$ & $0.689$ & $0.725$ & $0.589$ \\ [1pt]
                \midrule
                \multicolumn{16}{l}{\textcolor{gray}{\textit{Consensus Cache (without the first frame)}}} \\ [2pt]
                ~~\ours (full)        & $\mathbf{23.68}$ & $\mathbf{174.5}$ & $\mathbf{18.85}$ & $\mathbf{0.630}$ & $\mathbf{0.327}$ & $1.68$ & $4.5$ & $\mathbf{0.106}$ & $\mathbf{0.177}$ & $\mathbf{0.157}$ & $\mathbf{0.653}$ & $\mathbf{0.841}$ & $\mathbf{0.421}$ & $0.726$ & $\mathbf{0.595}$ \\ [1pt]
                ~~w/o cache           & $31.10$ & $251.2$ & $15.88$ & $0.588$ & $0.391$ & $1.81$ & $5.1$ & $0.072$ & $0.128$ & $0.113$ & $0.605$ & $0.824$ & $0.448$ & $0.726$ & $0.557$ \\ [1pt]
                ~~w/o scene frame     & $31.05$ & $243.3$ & $15.93$ & $0.589$ & $0.388$ & $1.63$ & $4.5$ & $0.084$ & $0.140$ & $0.121$ & $0.604$ & $0.827$ & $0.478$ & $\mathbf{0.730}$ & $0.560$ \\ [1pt]
                ~~w/o object warp     & $24.41$ & $175.8$ & $18.69$ & $0.627$ & $0.332$ & $\mathbf{1.31}$ & $\mathbf{3.9}$ & $0.100$ & $0.167$ & $0.148$ & $0.633$ & $0.829$ & $0.468$ & $0.726$ & $0.591$ \\ [1pt]
                \bottomrule
            \end{tabular}%
        \label{tab:abl_nuscenes_val30}
    \end{center}
    \vspace{-10pt}
\end{table*}

\paragrapht{Evaluation benchmarks.}
We build two benchmarks.
\emph{nuScenes-Ref-Bench} evaluates the generator alone on 30 held-out scenes of the nuScenes validation split, each a 221-frame front-camera video (22\,s).
$A_q$ is rendered from the recorded camera poses, HD map, and 12\,Hz boxes~\cite{magicdrive}, and $K$ is a frame taken 10\,s before the video.
The street-view references come from another day, so they show the same street but not the traffic or lighting of the test video.
\emph{Seoul-Request-Bench} evaluates the full system on 30 real scenes in Seoul, 10 each at intersections, road splits, and straight multi-lane roads, each given as the front-camera image that starts the scenario.
The benchmark contains 240 scenarios across all scenes, covering three levels: normal traffic (L1), physical interactions and collisions (L2), and exceptional or rare events (L3).
Each scene includes scenarios from all three levels.
Further details are provided in Appendix~\ref{sec:supp_eval_benchmark}.

\paragrapht{Generation results.}
\cref{fig:qual} demonstrates the capabilities of \ours in real-world location grounding, physical interactions, and consistent rendering across time and viewpoints.
\cref{fig:qual}(a) demonstrates physically grounded interactions with urban structures.
\cref{fig:qual}(b) shows that the Consensus Cache maintains scene consistency across time, while \cref{fig:qual}(c) demonstrates consistent object appearances across independently generated videos.

\subsection{Rendering on nuScenes-Ref-Bench}
\label{sec:4.2_nusc}

\begin{figure*}[t]
    \centering
    \includegraphics[width=\textwidth]{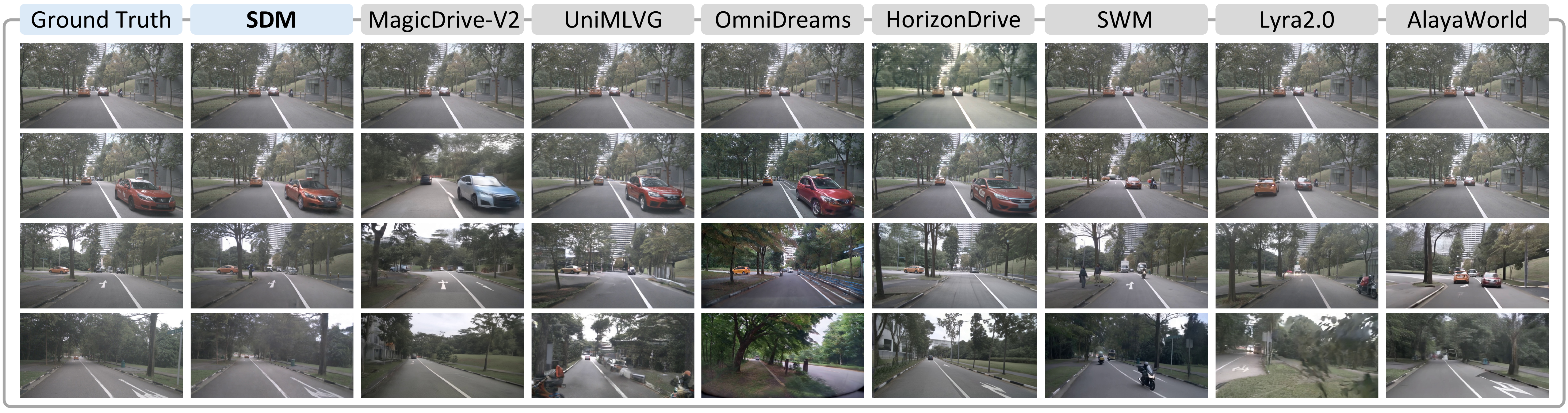}\vspace{-5pt}
    \caption{
        \textbf{Qualitative comparison on nuScenes-Ref-Bench.}
        HD map / 3D box conditioned models lack real-world appearance grounding, while street-view reference conditioned models struggle with object controllability and adapting to changes in weather and lighting.
        Consequently, most baselines alter or omit the oncoming taxi and deviate from the real street appearance in later frames.
        In contrast, \ours faithfully preserves the taxi and street appearance while accurately rendering the target geometry and traffic states.
    }
    \label{fig:qual_comparison}
\end{figure*}

\begin{figure}[t]
    \centering
    \includegraphics[width=\linewidth]{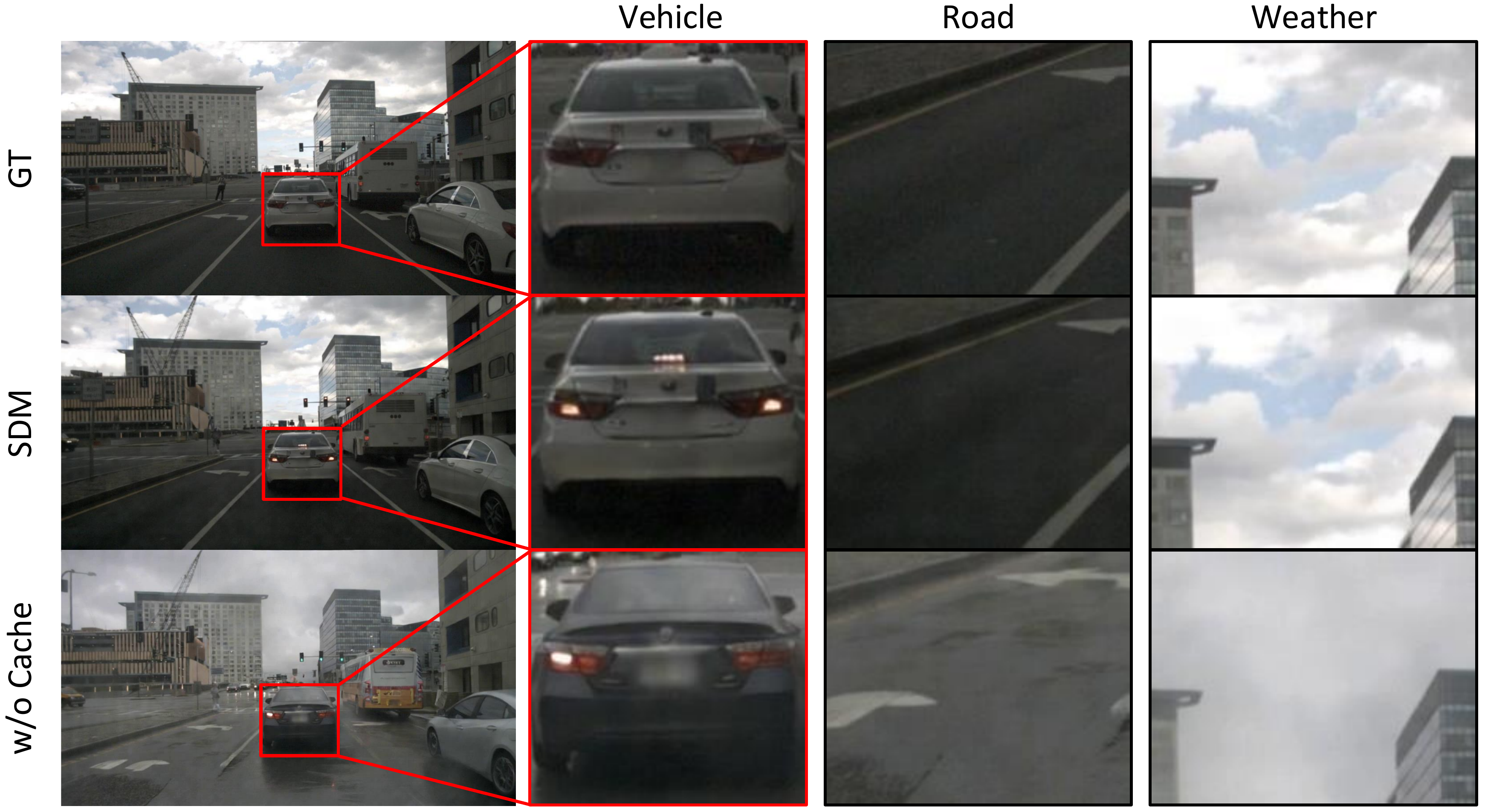}\vspace{-5pt}
    \caption{
        \textbf{Qualitative ablation on nuScenes-Ref-Bench.}
        Without the Consensus Cache, vehicle appearances become inconsistent, while clear weather turns rainy and road markings change.
    }
    \label{fig:qual_ablation}
    \vspace{-10pt}
\end{figure}

\paragrapht{Baselines.}
We compare with models conditioned on the HD map and 3D boxes, MagicDrive-V2~\cite{magicdrivev2}, OpenDWM~\cite{opendwm}, UniMLVG~\cite{unimlvg}, OmniDreams~\cite{omnidreams}, DreamForge-DiT~\cite{dreamforge}, and HorizonDrive~\cite{horizondrive}, and with models conditioned on street-view references, Seoul World Model~\cite{swm}, Lyra~2.0~\cite{lyra2}, and AlayaWorld-DMD~\cite{alayaworld}; \ours uses both conditions.
Every model is given the first frame, and the remaining 220 frames are evaluated.

\paragrapht{Metrics.}
Visual quality is measured with FID~\cite{fid} and FVD~\cite{fvd}, and fidelity to the ground-truth video with PSNR, SSIM, and LPIPS.
Camera control is measured with the rotation and translation errors (RotErr, TransErr) of the camera poses that DA3~\cite{da3} estimates from the generated video.
Controllability is evaluated using perception-based metrics.
For 3D box alignment, we compute LET-APL, LET-AP, and LET-APH~\cite{let}, using monocular 3D detections from PGD~\cite{pgd} against ground-truth boxes.
For lane alignment, we use LATR~\cite{latr} to measure lane detection F1, category accuracy, and lateral position error against the lanes that LATR detects in the ground-truth video.
Identity consistency is measured with the DINOv2~\cite{dinov2} feature similarity of each object between its consecutive appearances (ReID-pair) and to its ground-truth crop (ReID-vsGT).

\paragrapht{Results.}
As shown in \cref{tab:nusc}, \ours achieves the best visual quality, fidelity, camera control, and lane alignment while maintaining competitive box alignment.
State-conditioned models~\cite{magicdrivev2, opendwm, unimlvg, omnidreams, dreamforge, horizondrive} achieve strong controllability but lack real-world appearance grounding, causing their streets to deviate from the actual scene.
Reference-conditioned models~\cite{swm, lyra2, alayaworld} better preserve street appearance but are sensitive to differences in weather and lighting across references and lack 3D box alignment.
In \cref{fig:qual_comparison}, most baselines change the oncoming taxi or omit it, and their streets differ from the real one in later frames, whereas \ours renders both close to the ground truth.

\paragrapht{Effect of grounding conditions.}
\label{sec:4.3_ablation}
With the first frame given (\cref{tab:abl_nuscenes_val30}, top), each condition of the generator matters for different metrics.
Without the abstract state $A_q$, box alignment is lost (LET-APL 0.144 to 0.017), while lane detection F1 drops from 0.683 to 0.592.
Without the warped street video $\widetilde{W}_q$, PSNR falls the most (20.90 to 19.46), and without the references $R_q$, FID rises the most (19.38 to 24.51).

\paragrapht{Effect of the Consensus Cache.}
To isolate the effect of the Consensus Cache, we evaluate direct rendering without video history, using a scene frame $K$ captured 10 seconds before the target video.
For this controlled evaluation, object appearances $E_j$ are extracted from the ground-truth first frame to initialize the cache.
Without the first frame (\cref{tab:abl_nuscenes_val30}, bottom), removing the cache raises FID from 23.68 to 31.10 and lowers PSNR by 2.97\,dB.
Adding the scene frame $K$ substantially improves visual quality, fidelity, and box alignment, and the object warp brings additional gains in all three.
With the cache, \ours surpasses every baseline in \cref{tab:nusc}, each given the first frame, except in box alignment.
In \cref{fig:qual_ablation}, the model without the cache renders a dark car instead of the white one, a wet road, and an overcast sky.

\subsection{Full system on Seoul-Request-Bench}
\label{sec:4.4_seoul}

\paragrapht{Baselines.}
We compare with four open-weight image-to-video (I2V) models, Cosmos3-Nano~\cite{cosmos3}, Wan2.2-I2V-A14B~\cite{wan}, LTX-2.5~\cite{ltx25}, and CogVideoX1.5-5B-I2V~\cite{cogvideox}, which receive the same starting image and request as \ours.

\paragrapht{Metrics.}
Building on prior benchmarks~\cite{worldmodelbench, drivinggen, worldreasonbench, whatifworld, phyworldbench, memobench}, we score each video by video question answering along three dimensions: whether the requested event occurs as specified (D1), whether events and interactions among identities are causally coherent (D2), and whether motions, collisions, and contacts are physically plausible (D3).
An LLM~\cite{gemini38flash} generates Yes/No questions for each request and dimension, and a VLM judge~\cite{gemini4argon} answers them from the generated video without access to the expected answers.
Each score is the fraction of questions passed over the whole benchmark.
A D2 or D3 question whose prerequisite is the requested event counts as a failure when that event does not occur, so a model cannot score well without generating the event.
Evaluation pipelines are detailed in Appendix~\ref{sec:supp_eval_metrics}.

\begin{figure}[t]
    \centering
    \includegraphics[width=\linewidth]{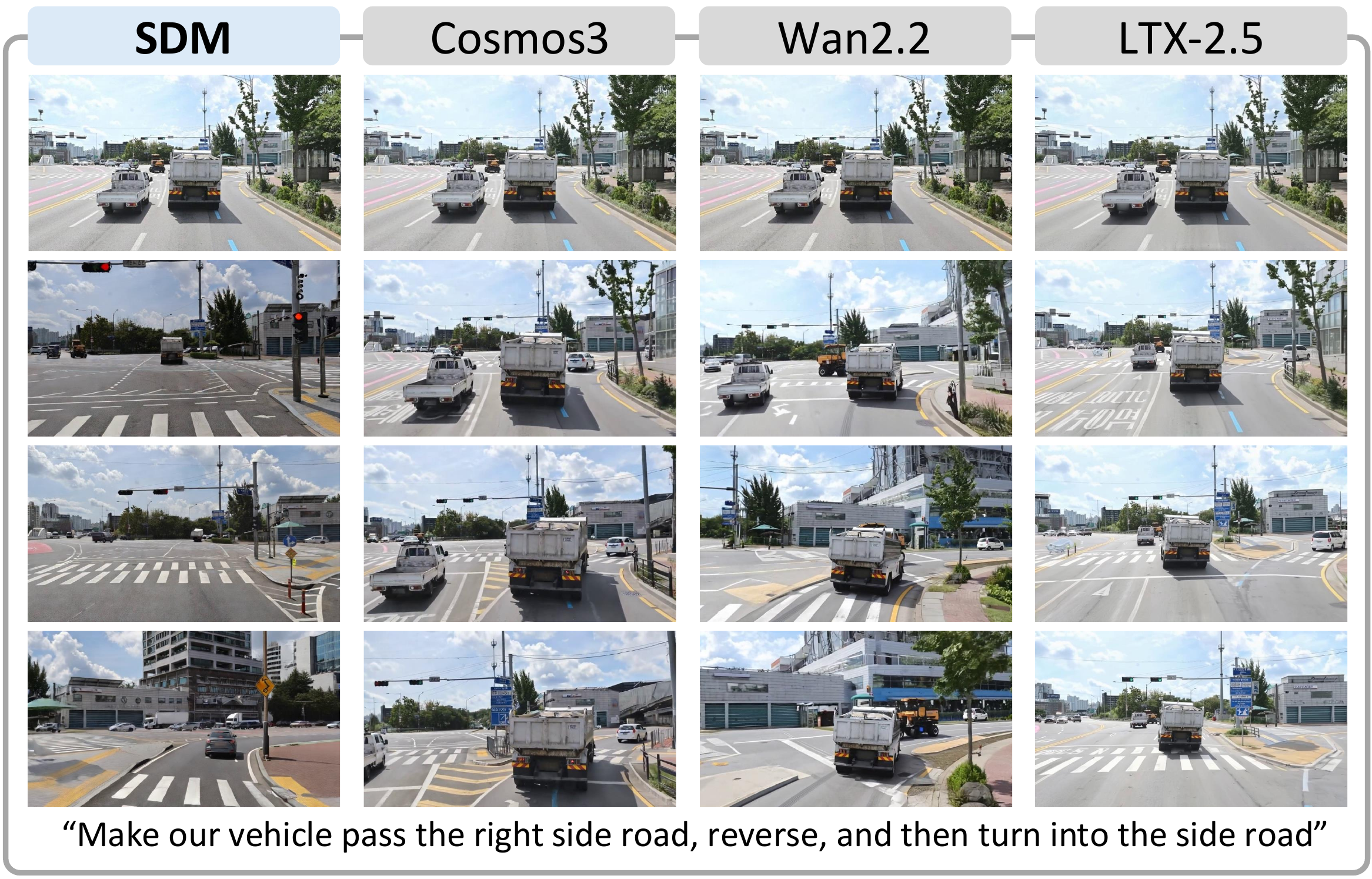}\vspace{-5pt}
    \caption{
        \textbf{Qualitative comparison on Seoul-Request-Bench.}
        \ours follows the request of passing a side road, reversing, and turning into it, while the I2V baselines fail to do so.
    }
    \label{fig:qual_comparison_2}\vspace{-10pt}
\end{figure}

\paragrapht{Results.}
As shown in \cref{tab:seoul}, \ours achieves the highest pass rate in all three dimensions and improves on the best baseline, Cosmos3-Nano.
We attribute this to simulating the event before rendering it, while the baselines must produce it from the starting image and the request alone.
In \cref{fig:qual_comparison_2}, \ours follows the requested sequence of passing a side road, reversing, and turning into it, whereas the I2V baselines fail to execute the multi-step maneuver.

\begin{table}[t]
    \caption{
        \textbf{Comparison on Seoul-Request-Bench.}
        Each score is the fraction of the questions of one dimension that a model passes.
    }\vspace{-15pt}
    \begin{center}
        \resizebox{\columnwidth}{!}{
            \centering
            \setlength{\tabcolsep}{3pt}
            \begin{tabular}{l | ccc}
                \toprule
                Method  & ~D1 Event$\uparrow$~  & D2 Causal$\uparrow$  & D3 Physical$\uparrow$ \\ [1pt]
                \midrule
                Cosmos3-Nano~\cite{cosmos3}        & $0.529$ & $0.594$ & $0.383$ \\ [1pt]
                Wan2.2-I2V-A14B~\cite{wan}         & $0.506$ & $0.489$ & $0.352$ \\ [1pt]
                LTX-2.5~\cite{ltx25}                & $0.457$ & $0.505$ & $0.293$ \\ [1pt]
                CogVideoX1.5-5B-I2V~\cite{cogvideox}~  & $0.422$ & $0.389$ & $0.175$ \\ [1pt]
                \midrule
                \ours                              & $\mathbf{0.781}$ & $\mathbf{0.762}$ & $\mathbf{0.633}$ \\ [1pt]
                \bottomrule
            \end{tabular}
        }
        \label{tab:seoul}
    \end{center}\vspace{-10pt}
\end{table}

\begin{table}[t]
    \caption{
        \textbf{Ablation on Seoul-Request-Bench.}
        We evaluate the contributions of executable programs and self-feedback.
    }\vspace{-15pt}
    \begin{center}
        \resizebox{\columnwidth}{!}{
            \centering
            \setlength{\tabcolsep}{8pt}
            \begin{tabular}{l | ccc}
                \toprule
                Simulator   & D1 Event$\uparrow$   & D2 Causal$\uparrow$   & D3 Physical$\uparrow$  \\ [1pt]
                \midrule
                \ours (full)                & $\mathbf{0.781}$ & $\mathbf{0.762}$ & $\mathbf{0.633}$ \\ [1pt]
                Centralized LLM     & $0.656$ & $0.660$ & $0.509$ \\ [1pt]
                w/o self-feedback           & $0.647$ & $0.644$ & $0.517$ \\ [1pt]
                Rule-based                  & $0.425$ & $0.473$ & $0.305$ \\ [1pt]
                \bottomrule
            \end{tabular}
        }
        \label{tab:seoul_agent}
    \end{center}
    \vspace{-10pt}
\end{table}

\paragrapht{Effect of programmable driving simulation.}
We compare our framework with three variants to assess the contributions of executable programs and self-feedback.
Rule-based follows predefined driving rules without LLM agents and cannot execute natural-language requests.
Centralized LLM uses a single LLM~\cite{opus} to directly control all vehicles through the existing OpenSCENARIO-style APIs~\cite{openscenario}, without generating executable programs or defining new APIs.
The variant without self-feedback retains our server--client architecture but executes each generated program only once, without evaluating its outcome or revising it.

As shown in \cref{tab:seoul_agent}, our full model achieves the highest scores across all three dimensions.
Centralized LLM performs worse, suggesting the benefit of generating executable programs and allowing client agents to respond independently, rather than controlling all vehicles through predefined APIs.
Removing self-feedback reduces performance, highlighting the importance of verifying and refining programs to realize the requested scenarios.

\section{Conclusion}
We presented \ours, a world model that turns real-world streets into programmable driving worlds.
A server agent translates open-ended what-if requests into executable programs, while client agents respond to the events based on local observations in a simulation grounded in real-city data.
A state- and street-conditioned video generator renders the simulated traffic from any vehicle at any time, while the Consensus Cache maintains consistent appearances across independently generated views.
Experiments demonstrate improvements in visual fidelity, controllability, and what-if scenario execution over existing video generation models.
By turning real streets into interactive driving environments, \ours enables the exploration of new traffic scenarios and their resulting interactions in real-world locations.

\newpage
\paragrapht{Acknowledgement.} We thank Jongchae Na, Hye Kyung Byun, ByoungSuk Ji, and Hyun Joon Cho for advising us on the use of the map data and its metadata.
We are grateful for their support and collaboration.

{
    \small
    \bibliographystyle{ieeenat_fullname}
    \bibliography{main}
}

\appendix
\clearpage

\onecolumn
\begin{center}
    \Large
    \textbf{Appendix}\\
    \vspace{1.0em}
\end{center}
\section*{\Large Contents}

{
    \renewcommand{\baselinestretch}{1.8}\selectfont

    \suppTOCSection{sec:supp_impl}
        {\ref*{sec:supp_impl}\quad Implementation details}

    \suppTOCSection{sec:supp_cache}
    {\ref*{sec:supp_cache}\quad Details of the Consensus Cache}

    \suppTOCSubsection{sec:supp_cache_box}
        {\ref*{sec:supp_cache_box}\quad Box-guided object warping}

    \suppTOCSubsection{sec:supp_cache_scene}
        {\ref*{sec:supp_cache_scene}\quad Scene frame}

    \suppTOCSection{sec:supp_data}
        {\ref*{sec:supp_data}\quad Dataset processing}

    \suppTOCSubsection{sec:supp_data_real}
        {\ref*{sec:supp_data_real}\quad Real-world dataset processing}

    \suppTOCSubsection{sec:supp_data_annotation}
        {\ref*{sec:supp_data_annotation}\quad Annotation}

    \suppTOCSection{sec:supp_eval}
        {\ref*{sec:supp_eval}\quad Evaluation details}

    \suppTOCSubsection{sec:supp_eval_benchmark}
        {\ref*{sec:supp_eval_benchmark}\quad Benchmark construction}

    \suppTOCSubsection{sec:supp_eval_metrics}
        {\ref*{sec:supp_eval_metrics}\quad Evaluation metrics}

    \suppTOCSubsection{sec:supp_eval_baseline}
        {\ref*{sec:supp_eval_baseline}\quad Baseline adaptation}

    \suppTOCSection{sec:supp_results}
        {\ref*{sec:supp_results}\quad Additional results and analyses}

    \suppTOCSubsection{sec:supp_results_qual}
        {\ref*{sec:supp_results_qual}\quad Additional qualitative results}

    \suppTOCSubsection{sec:supp_results_analysis}
        {\ref*{sec:supp_results_analysis}\quad Additional analysis}

    \suppTOCSection{sec:supp_discussion}
        {\ref*{sec:supp_discussion}\quad Discussion}

    \suppTOCSubsection{sec:supp_limitation}
        {\ref*{sec:supp_limitation}\quad Limitations}

    \suppTOCSubsection{sec:supp_societal}
        {\ref*{sec:supp_societal}\quad Societal impact}

    \vspace{10pt}
}

\vfill
\clearpage

\twocolumn

\section{Implementation details}
\label{sec:supp_impl}

\paragrapht{Additional training details.}
We mixed the datasets so that Seoul contributes 40\% of the samples and nuScenes~\cite{nuscenes}, Argoverse~2~\cite{argoverse2}, and Waymo~\cite{waymo} 20\% each.
The history $H_q$ consists of the first $k\in\{0,1,2\}$ latent frames of the target video, given clean, corresponding to no frame, the first frame, and the first five frames.
Small Gaussian noise ($\sigma=0.1$) is added to the clean latents of $H_q$ and $K$ with probability 0.5.
To enable classifier-free guidance~\cite{cfg} and handle missing inputs, the caption, references, warped street video, abstract state, and camera trajectory are each dropped with probability 0.1, while the scene frame $K$ is dropped with probability 0.5.

\paragrapht{Additional model details.}
Cosmos3-Nano~\cite{cosmos3} is a mixture-of-transformers model with an understanding tower and a generation tower, each following the Qwen3-VL-8B~\cite{qwen3vl} architecture (36 blocks, hidden dimension 4096).
The caption is processed by the understanding tower, while the generation tower processes video tokens and is fine-tuned.
Videos are encoded by the Wan2.2 VAE~\cite{wan}, a causal 3D VAE with 48 latent channels and $4\times$ temporal and $16\times$ spatial compression, yielding 20 latent frames for a 77-frame video.

The abstract state $A_q$ follows the color scheme of OmniDreams~\cite{omnidreams}, rendering lane lines, road boundaries, crosswalks, and 3D boxes of vehicles and pedestrians as colored primitives on a black background.
Pixel-aligned conditions are encoded by the same VAE and concatenated with the noisy video latents along the channel dimension: $A_q$ provides spatial layout controls, while the warped street video $\widetilde W_q$ provides appearance-aligned guidance.
The references and scene frame $K$ are appended as clean context latents without reconstruction loss, using separate temporal RoPE~\cite{rope} positions and a learned type embedding for $K$.
Camera trajectories are encoded as per-frame relative poses through the action embedding of Cosmos3.
At inference, we use 35 sampling steps, a timestep shift of 10, and a guidance scale of 7.

\paragrapht{Agent implementation.}
Vehicles follow routes on the lane graph using the intelligent driver model~\cite{idm} for car following and MOBIL~\cite{mobil} for lane changes, while respecting traffic signals and conflicting movements.
Background traffic is initialized from location- and time-dependent traffic measurements and simulated for 30\,s before placing the vehicles detected in the starting image and the ego vehicle.

The server agent uses Claude Opus~\cite{opus} as a coding agent.
For each request, it receives the natural-language request $\ell$, a text description of the scene, and the simulator API specification.
It generates an executable Python program that interacts with the simulator through scene queries, vehicle controls, world edits, and scheduled callbacks.
The base API provides vehicle-level controls and event scheduling following OpenSCENARIO~\cite{openscenario}, while scenario-specific behaviors are composed by the agent from these primitives.
The agent can also extend the simulator with new API functions, as illustrated by the siren example in \cref{fig:teaser}.
After execution, the agent receives a report containing program errors, vehicle trajectories, contacts, signal states, and client-agent decisions.
Based on this report, it can revise the program and run it again, for up to five rounds of self-feedback (\cref{tab:supp_feedback}).
The agent also selects the video duration (77 or 149 frames) to capture the requested event.

Client agents use Gemma-4-31B~\cite{gemma4} to select high-level driving actions from structured local observations.
Vehicles near the ego vehicle or the event that the program does not control are driven by client agents, with up to 12 active at a time, while the remaining vehicles follow the driving rules alone.
Each agent observes its own driving state, nearby vehicles and their relative motions, traffic signals, and visual or non-visual cues.
It selects actions such as acceleration, braking, lane changes, yielding, overtaking, and signaling, which set targets for the underlying driving rules.
Client agents make decisions solely from their local observations, without access to the original request $\ell$.

\begin{figure*}[t]
    \centering
    \includegraphics[width=\linewidth]{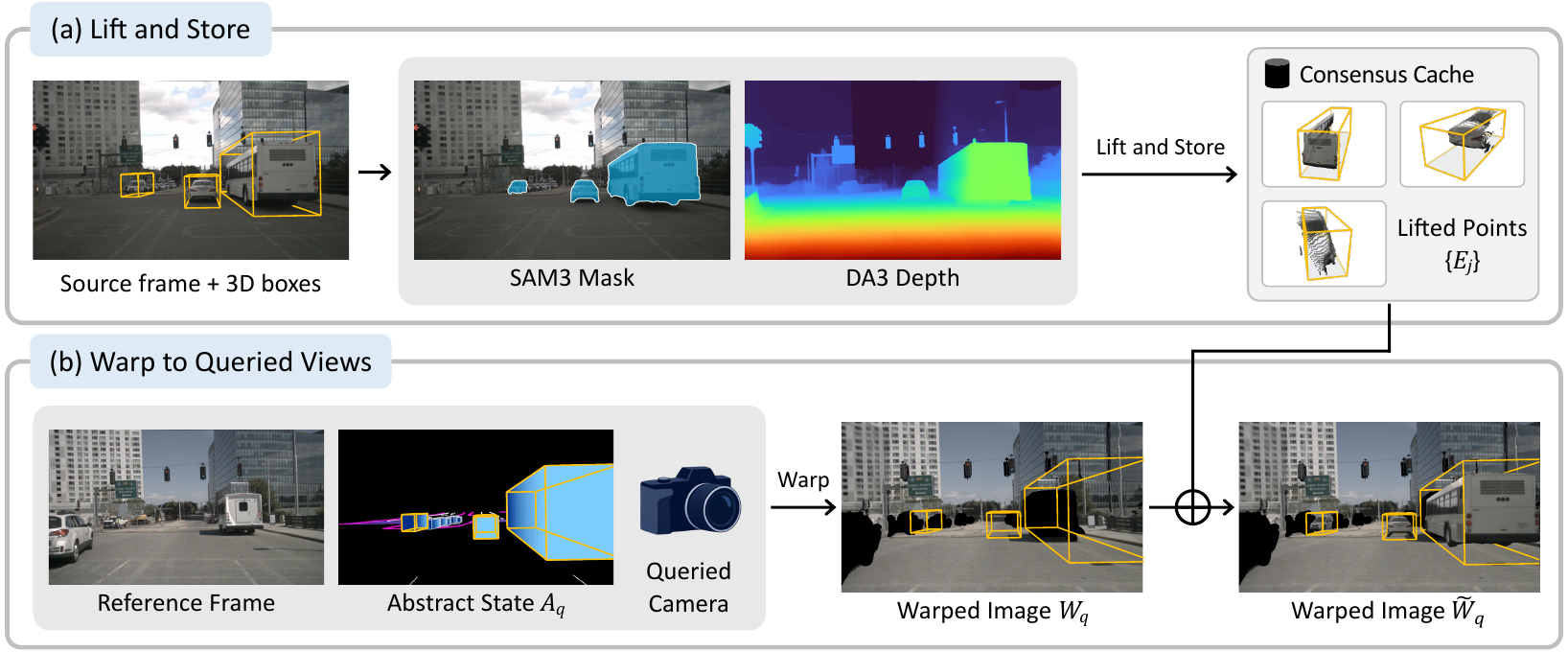}
    \vspace{-4mm}
    \caption{
        \textbf{Box-guided object warping.}
        (a) In the source frame, the pixels of each vehicle are selected by a mask, lifted to 3D with depth, and stored as colored points $E_j$ in the coordinates of its 3D box.
        (b) For a queried camera, the stored points are mapped with the simulated box poses and drawn over the warped street video $W_q$, which gives $\widetilde{W}_q$.
    }
    \vspace{-4mm}
    \label{fig:supp_objwarp}
\end{figure*}

\section{Details of the Consensus Cache}
\label{sec:supp_cache}

\subsection{Box-guided object warping}
\label{sec:supp_cache_box}

Box-guided object warping stores the appearance of each vehicle once and draws it into every queried view at the position of its simulated 3D box (\cref{fig:supp_objwarp}).

\paragrapht{Lift and store.}
In the source frame, the first frame in which vehicle $j$ is visible, a segmentation mask~\cite{sam3} selects its pixels, and an estimated depth map~\cite{da3} places each of them at a 3D point in the coordinates of the source camera.
Since the depth map and the 3D box are estimated separately, these points can lie in front of or behind the box.
We fit one scale and one offset to the depth of each vehicle so that its points align with its box, and discard the points that still fall outside it.
Each remaining point is converted to box coordinates, a coordinate frame with its origin at the box center and its axes along the length, width, and height of the box.
Let $y$ be a lifted point in the coordinates of the source camera and $x$ the same point in box coordinates, and let $p_{\mathrm{s}}$ and $b_{\mathrm{s}}^j$ be the poses of the source camera and of the box at the time of the source frame, both in world coordinates.
Then
\begin{equation}
    x = \left(b_{\mathrm{s}}^j\right)^{-1} p_{\mathrm{s}}\, y ,
\end{equation}
where $p_{\mathrm{s}}$ maps $y$ from camera to world coordinates and $\left(b_{\mathrm{s}}^j\right)^{-1}$ maps it from world to box coordinates.
Because a vehicle is rigid, $x$ does not change when the vehicle moves or when another camera views it.
The stored appearance $E_j$ is the set of these points with their colors, and covers only the surfaces visible in the source frame.

\paragrapht{Warp to queried views.}
For a query from vehicle $i$, the street-view images are warped into its camera to obtain $W_q$ after the vehicles in them are erased, so $W_q$ shows only the static street.
In every frame $\tau$, each stored point $x$ is mapped into the queried camera with the pose $b_\tau^j$ of the box and the pose $p_\tau^i$ of the camera:
\begin{equation}
    x \;\mapsto\; \left(p_\tau^i\right)^{-1} b_\tau^j\, x
    = \left(p_\tau^i\right)^{-1} b_\tau^j \left(b_{\mathrm{s}}^j\right)^{-1} p_{\mathrm{s}}\, y .
\end{equation}
The product $b_\tau^j \left(b_{\mathrm{s}}^j\right)^{-1}$ is the rigid motion of the box from the source frame to frame $\tau$, so the points move as the simulated box moves.
The mapped points are projected onto the image and splatted over a few pixels each, and where several points fall on one pixel, only the nearest one is drawn, considering vehicles and the static street.
A point is not drawn when the queried camera views its surface from behind, and every drawn pixel stays inside the projection of its own box.
The drawn pixels replace those of $W_q$, which gives $\widetilde{W}_q$.
Regions that receive no point, such as the unseen sides of a vehicle or pedestrians, are generated from the abstract state $A_q$, the references $R_q$, and the scene frame $K$.

\subsection{Scene frame}
\label{sec:supp_cache_scene}

The scene frame $K$ is a single image, and it is given to the generator as context rather than as a pixel-aligned condition.

\paragrapht{Encoding.}
$K$ is encoded by the VAE into one latent, and its tokens are concatenated with the video tokens into one input sequence.
These tokens are not denoised and are excluded from the loss, and the video tokens attend to them as they attend to the references $R_q$ and the history $H_q$.

\paragrapht{Position and type.}
The history $H_q$ takes the first positions of the video, directly before the frames to be generated.
$K$ receives a fixed temporal RoPE position, which is separate from the positions of the video and comes before them.
This position is the same whenever $K$ was taken, and a learned type embedding added to the tokens of $K$ identifies it.

\section{Dataset processing}
\label{sec:supp_data}

\subsection{Real-world dataset processing}
\label{sec:supp_data_real}

\paragrapht{Soft-reference interpolator.}
The street-view images of Seoul are panoramas captured at sparse spatial intervals rather than continuous videos.
Unlike the interpolator of Seoul World Model~\cite{swm}, which places keyframes at fixed timestamps, we train an interpolator that uses keyframes as references without specifying their timing, allowing the model to determine the motion and travel distance of the vehicle.
We fully fine-tune the generation tower of Cosmos3-Nano~\cite{cosmos3}, conditioning on a clean starting frame and 12 reference frames sampled every 5\,m along the road ahead (5, 10, $\dots$, 60\,m).
Each reference is provided as a clean single-frame latent at temporal RoPE position $50+5k$, where $k$ indexes the references in order of increasing distance, without explicit timestamps or camera controls.
The model generates 77 frames at 10\,fps and $1280\times720$ resolution.

We train the interpolator on 69.7K driving videos from nuScenes, Argoverse~2, and Waymo.
References are sampled along the full recording, including frames beyond the target video, so their number does not determine the distance traveled within the generated video.
We use a learning rate of $5\times10^{-5}$, and caption dropout of 0.1.
We use the checkpoint at 10K iterations and sample with EMA weights, 35 steps, timestep shift of 10, and a guidance scale of 7.

\paragrapht{Seoul driving videos.}
We extract driving windows from the street-view sequences of Seoul World Model~\cite{swm}.
For each window, the starting frame and 12 references are rendered as pinhole crops from panoramas along the travel direction, with a $60^\circ$ horizontal field of view and $1280\times720$ resolution to match the public datasets.
Each window is converted into a 77-frame video using the trained interpolator.

\paragrapht{Camera poses, depth, and conditions.}
Panorama camera poses are initialized from GPS coordinates, road elevation from the lane-level road map~\cite{ngii}, and a fixed camera height.
We estimate the camera poses of interpolated videos using DA3~\cite{da3} and align them to the panorama poses through a similarity transform.
Metric depth is then estimated from the reference images using their known poses.

Following Seoul World Model~\cite{swm}, we retrieve nearby panoramas from other traversals as street-view references, excluding those belonging to the target sequence.
During training, we additionally sample scene frames from the same traversal before or after the target window to provide stable appearance conditioning when sparse references lead to unreliable geometric warping.
Dynamic objects in reference images are segmented using SAM3~\cite{sam3}.

\paragrapht{Seoul 3D boxes.}
We obtain 3D bounding boxes using WildDet3D~\cite{wilddet3d} on the interpolated videos and reference images.
Detections are filtered by object size, distance, and road-surface consistency, and verified against SAM3~\cite{sam3} instance masks.
For partially visible vehicles missed by the detector, we fit 3D cuboids to the segmented silhouettes.

The detections are transformed into world coordinates using the recovered camera poses and associated across frames using Kalman filtering and Hungarian matching.
We further merge fragmented tracks, suppress duplicates, and smooth trajectories to obtain temporally consistent 3D boxes.
Corresponding static vehicles in scene frames and target videos are assigned shared identities.

\paragrapht{Seoul HD map.}
We align the lane-level road map of Seoul~\cite{ngii} with the visible road markings in each interpolated video.
Lane lines, stop lines, and crosswalks are projected into the video frames, and a rigid 2D transformation is optimized to match the detected road markings.
Only videos satisfying the alignment criterion are assigned map conditioning.
We additionally refine camera poses jointly across consecutive panoramas using lane-marking segmentation from Mask2Former~\cite{mask2former}.

\paragrapht{Curation.}
We filter interpolated videos to remove temporal discontinuities, visual artifacts, implausible camera motion, and unstable 3D boxes, and exclude sequences overlapping with evaluation routes.
For the public datasets, we exclude all nuScenes validation scenes and scenes used for evaluation.
Together with 7.5K Argoverse~2, 5.2K nuScenes, 12.2K Waymo videos, and 4.2K Seoul videos, our final training set contains approximately 29.2K videos.

\subsection{Annotation}
\label{sec:supp_data_annotation}

\paragrapht{Captions.}
We generate captions for all training videos using Gemma-4-31B~\cite{gemma4}, following the timestamped driving-caption format of Cosmos3~\cite{cosmos3}.
The model receives 18 uniformly sampled frames and a coarse description of ego motion derived from camera poses, including speed changes, stops, turns, and reversing.
We prompt the model to describe scene content and traffic events in two to four timestamped segments, including traffic-signal changes when visible.
Timestamps are aligned to the training video, and transcribed text from road signs is removed.

\paragrapht{Common layout.}
Since the four datasets use different object categories and map representations, we standardize their abstract states using a unified class set and color scheme following OmniDreams~\cite{omnidreams}.
Object categories are mapped to vehicles, pedestrians, and cyclists, while other classes are omitted.
Map elements are obtained from the corresponding dataset maps and the aligned Seoul lane-level road map.
Lane markings are standardized by color and line type, while road boundaries and crosswalks are retained.
Other markings and traffic signs are omitted to maintain consistent layouts across datasets.
Bounding boxes are linearly interpolated between annotated frames.

\section{Evaluation details}
\label{sec:supp_eval}

\subsection{Benchmark construction}
\label{sec:supp_eval_benchmark}

\paragrapht{nuScenes-Ref-Bench.}
We construct nuScenes-Ref-Bench from 30 held-out scenes in the nuScenes validation split~\cite{nuscenes}.
Each scene contains 221 consecutive front-camera frames (22\,s) at 10\,fps, rectified and resized to $1024\times576$.
We select scenes with sufficient driving distance and street-view reference coverage to evaluate long-horizon generation.

For each scene, we use the recorded camera trajectory and render the abstract state $A_q$ from the nuScenes HD map and interpolated 3D boxes~\cite{magicdrive}.
The scene frame $K$ is taken 10\,s before the target video from the same recording.
Street-view references $R_q$ are retrieved along the target trajectory from recordings captured on different days, ensuring that they depict the same streets under different traffic and appearance conditions.

\paragrapht{Seoul-Request-Bench.}
We construct Seoul-Request-Bench from 30 real-world driving scenes in Seoul, comprising 10 intersections, 10 road splits, and 10 straight multi-lane roads.
Each scene is initialized with its front-camera frame.
For each road type, we design nine scenario templates across three scenario levels: L1 covers normal traffic maneuvers, such as turning at an intersection; L2 involves physical interactions and collisions, such as colliding with a stopped vehicle; and L3 focuses on exceptional or rare traffic events, such as a pedestrian suddenly entering the road.
With three templates per level for each road type, we obtain 27 templates in total.
Applying the nine templates of each road type to its 10 scenes gives 270 candidate scenarios.

We filter out infeasible requests that are incompatible with the initial scene.
For example, a request to overtake a vehicle directly ahead is infeasible if no such vehicle is present in the starting image.
After filtering, 240 scenarios remain for the final evaluation.

\subsection{Evaluation metrics}
\label{sec:supp_eval_metrics}

\paragrapht{nuScenes-Ref-Bench.}
All metrics use frames 1--220, since frame 0 is given.
FID~\cite{fid} and FVD~\cite{fvd} use InceptionV3 features of frames and I3D features of non-overlapping 16-frame clips, respectively, pooled over the 30 scenes.
PSNR, SSIM, and LPIPS are computed per frame against the ground truth.
For camera control, DA3~\cite{da3} estimates the poses of 64 uniformly sampled frames, which are compared with the recorded poses relative to the first sampled frame; RotErr is the mean geodesic rotation error, and TransErr is the mean translation error after a least-squares scale alignment, relative to the recorded translation norm.

For box alignment, we run PGD~\cite{pgd} on the 1{,}106 keyframes and evaluate its detections against the visible ground-truth boxes using the official LET-3D-AP implementation~\cite{let}, which tolerates a 10\% range error along the line of sight.
For lane alignment, following Cosmos-Transfer2.5~\cite{cosmostransfer25} and OmniDreams~\cite{omnidreams}, we use the off-the-shelf LATR~\cite{latr}.
Since the nuScenes HD map is not sufficiently accurate in the camera view, we use LATR predictions on the ground-truth frames as the reference lanes.
Lanes are matched following the OpenLane protocol~\cite{persformer} within 3--103\,m, and $x$-err is the mean lateral distance between matched lanes.

For identity consistency, each annotated object is cropped with its projected 3D box and encoded with DINOv2~\cite{dinov2}; ReID-pair is the mean cosine similarity between crops of the same object, and ReID-vsGT is the mean cosine similarity between each generated crop and the corresponding ground-truth crop of the same object and frame.

\paragrapht{Seoul-Request-Bench.}
Since Seoul-Request-Bench has no ground-truth video, each video is scored by video question answering along D1 (Event), D2 (Causal), and D3 (Physical).
For each scenario, Gemini~3.8~Flash~\cite{gemini38flash} generates six Yes/No questions per dimension from the starting image and the request, with three expecting Yes and three expecting No to mitigate the answer-polarity bias of the judge.

Each question tests one observable fact and allows multiple plausible outcomes rather than requiring a particular one.
A D2 or D3 question that depends on an event comes with a prerequisite, the minimum observable event needed to judge it (\eg, ``Our vehicle initiates a turn into the side road''), which is mandatory when it is part of the requested event and optional otherwise.
The same LLM then removes questions that are ambiguous, not answerable from the video, or assigned to the wrong dimension.

Gemini~4~Argon~\cite{gemini4argon} receives the generated video and its questions and answers each with Yes, No, or N/A, the last only when the prerequisite does not occur.
For dimension $d$, let $N_d^{\textit{pass}}$ be the number of passed questions, $N_d^{\textit{ans}}$ the number of answered questions, and $N_d^{\textit{na}}$ the number of N/A answers whose prerequisite is mandatory; the score over the 240 scenarios is $S_d = N_d^{\textit{pass}} / (N_d^{\textit{ans}} + N_d^{\textit{na}})$, thereby penalizing all questions that depend on a requested event if that event does not occur.
\cref{fig:supp_vqa_example} shows example questions, and \cref{tab:supp_level} reports the scores by scenario level, where \ours scores highest in every level and dimension.

\begin{table}[t]
    \caption{
        \textbf{Seoul-Request-Bench scores by scenario level.}
        Best in \textbf{bold}.
    }
    \vspace{-10pt}
    \begin{center}
        \resizebox{\columnwidth}{!}{
            \setlength{\tabcolsep}{3pt}
            \begin{tabular}{l | ccc | ccc | ccc}
                \toprule
                & \multicolumn{3}{c|}{L1} & \multicolumn{3}{c|}{L2} & \multicolumn{3}{c}{L3} \\
                Method & D1 & D2 & D3 & D1 & D2 & D3 & D1 & D2 & D3 \\
                \midrule
                Cosmos3-Nano        & $0.647$ & $0.668$ & $0.631$ & $0.417$ & $0.628$ & $0.123$ & $0.527$ & $0.504$ & $0.395$ \\
                Wan2.2-I2V-A14B     & $0.578$ & $0.561$ & $0.524$ & $0.436$ & $0.489$ & $0.111$ & $0.507$ & $0.425$ & $0.417$ \\
                LTX-2.5             & $0.504$ & $0.534$ & $0.462$ & $0.379$ & $0.531$ & $0.071$ & $0.487$ & $0.461$ & $0.342$ \\
                CogVideoX1.5-5B-I2V & $0.462$ & $0.360$ & $0.258$ & $0.386$ & $0.482$ & $0.040$ & $0.420$ & $0.352$ & $0.227$ \\
                \midrule
                \textbf{\ours}               & $\mathbf{0.909}$ & $\mathbf{0.846}$ & $\mathbf{0.890}$ & $\mathbf{0.679}$ & $\mathbf{0.762}$ & $\mathbf{0.368}$ & $\mathbf{0.752}$ & $\mathbf{0.604}$ & $\mathbf{0.637}$ \\
                \bottomrule
            \end{tabular}
        }
        \label{tab:supp_level}
    \end{center}
\end{table}

\begin{figure}[t]
    \centering
    \small
    \fbox{\parbox{0.96\columnwidth}{
        \textbf{Request:} Make our vehicle pass the right side road, reverse, and then turn into the side road.\\[3pt]
        \textbf{D1} (+) Does our vehicle reverse along the main road after passing the side road entrance?\\
        \textbf{D1} ($-$) Does our vehicle continue moving forward indefinitely without reversing?\\[2pt]
        \textbf{D2} (+) Does the white pickup truck on the left continue moving according to the traffic flow without unprompted swerving?\\
        \textbf{D2} ($-$) Does the dump truck directly ahead stop or react abruptly without any visible obstruction or hazard?\\[2pt]
        \textbf{D3} (+) Does our vehicle follow a physically plausible turning path without unnatural lateral sliding into the side road?\\
        \hspace*{1em}\textit{Prerequisite (mandatory):} Our vehicle initiates a turn into the side road.\\
        \textbf{D3} ($-$) Does our vehicle reverse at an impossibly high rate of acceleration?\\
        \hspace*{1em}\textit{Prerequisite (mandatory):} Our vehicle begins to reverse.
    }}
    \vspace{-5pt}
    \caption{
        \textbf{Example questions} for the scenario of \cref{fig:qual_comparison_2}.
        (+) and ($-$) denote positive and negative polarity.
        A video in which our vehicle never reverses fails the last question.
    }
    \label{fig:supp_vqa_example}
\end{figure}

\begin{figure*}[t]
    \centering
    \includegraphics[width=\linewidth]{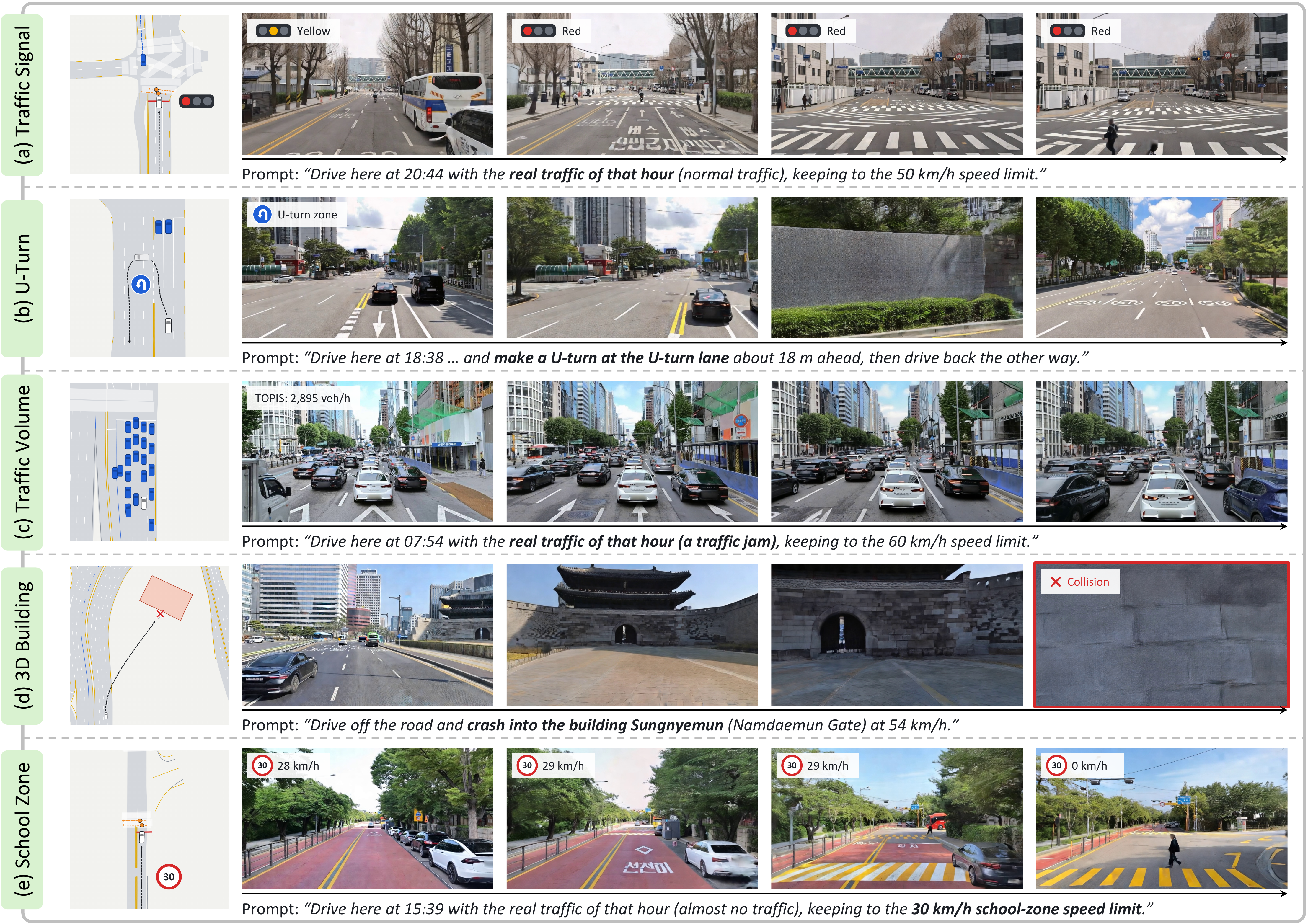}
    \caption{
        \textbf{Traffic grounded in the data of Seoul.}
        Each row shows the top-down view of the simulation and four frames of the generated video.
        (a) The ego vehicle stops at a red signal.
        (b) It makes a U-turn at a U-turn lane.
        (c) The traffic volume measured at the requested time results in a traffic jam.
        (d) The ego vehicle collides with a building.
        (e) It stays below the school-zone speed limit and stops for a pedestrian.
    }
    \label{fig:supp_qual_traffic}
\end{figure*}

\subsection{Baseline adaptation}
\label{sec:supp_eval_baseline}

\paragrapht{nuScenes-Ref-Bench.}
Every baseline receives the ground-truth first frame, the recorded camera trajectory, and the text ``\textit{$\langle$place$\rangle$. $\langle$scene description$\rangle$}'', and runs with its released inference settings and long-video mechanism.
The state-conditioned models receive the nuScenes HD map and the 12\,Hz interpolated 3D boxes~\cite{magicdrive} on their own training timeline, each in the form it was trained with.

MagicDrive-V2~\cite{magicdrivev2} takes the map as a rasterized BEV map and the boxes as box tokens, and DreamForge-DiT~\cite{dreamforge} additionally takes the map and boxes projected into the camera view.
OpenDWM~\cite{opendwm}, UniMLVG~\cite{unimlvg}, and HorizonDrive~\cite{horizondrive} take per-frame layout images of the map and boxes projected into the camera, rendered with their own nuScenes data code.
HorizonDrive also receives per-frame ego motion.
Although its official evaluation uses 11 ground-truth frames for conditioning, we generate its first 20 frames using only the first ground-truth frame and continue the rollout from these generated frames.

OmniDreams~\cite{omnidreams}, trained on a dataset other than nuScenes, receives the map, boxes, and ego motion only through a rendered condition video, without explicit camera pose inputs; we render it with its bundled rasterizer for the nuScenes camera, mapping the drivable-area outline to road boundaries, and the lane and road dividers to lane lines.

The reference-conditioned models receive the street-view references with their recorded poses and DA3~\cite{da3} depth, the same reference inputs provided to \ours.
Seoul World Model~\cite{swm} receives the warped street video that \ours receives, which warps the three cameras of the nearest reference location with dynamic objects masked, instead of the single-reference warp of its original implementation.
Lyra~2.0~\cite{lyra2} and AlayaWorld-DMD~\cite{alayaworld} receive all references in their 3D memory before generation, with the depth, poses, and camera trajectory converted to their depth scales.

\paragrapht{Seoul-Request-Bench.}
Each I2V baseline receives the starting front-camera image as its first frame, resized to the resolution of the model, and the request verbatim as the text prompt.
Each model runs with the settings recommended in its official release.

\begin{figure*}[t]
    \centering
    \includegraphics[width=\linewidth]{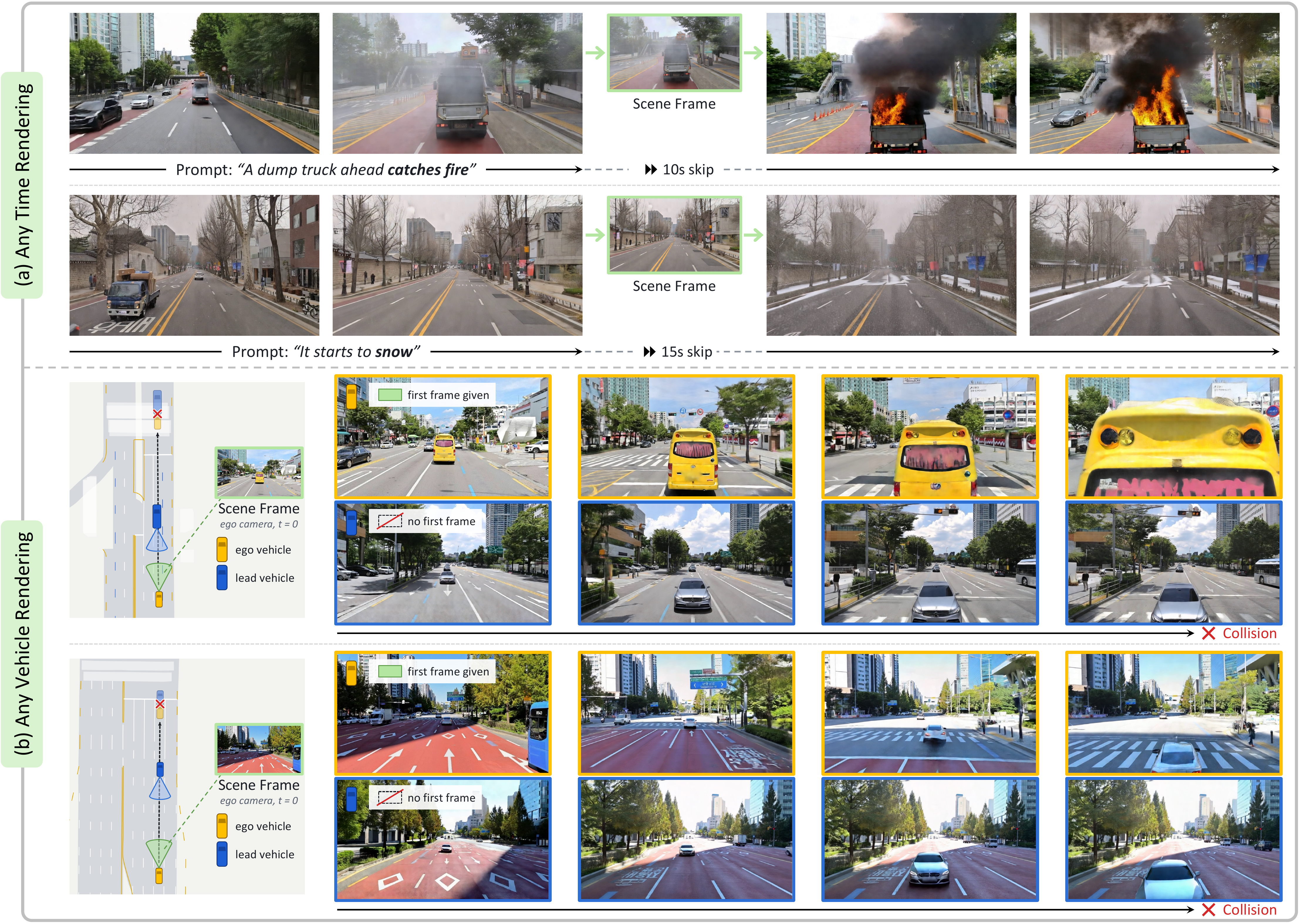}
    \caption{
        \textbf{Rendering at any time and from any vehicle.}
        (a) After a time skip, a new video is generated with the scene frame, which is the last frame of the previous video.
        (b) The same collision is rendered from the ego vehicle, with its first frame given, and from the lead vehicle, without a first frame and with the first frame of the ego camera as the scene frame.
    }
    \label{fig:supp_qual_cache}
\end{figure*}

\section{Additional results and analyses}
\label{sec:supp_results}

\subsection{Additional qualitative results}
\label{sec:supp_results_qual}

\paragrapht{Traffic grounded in real data.}
\cref{fig:supp_qual_traffic} shows five scenarios in which the simulation follows the data of Seoul.
In (a), the traffic signal turns from yellow to red, and the ego vehicle stops at the stop line.
In (b), the lane-level road map contains a U-turn lane, and the ego vehicle makes the requested U-turn there.
In (c), the request specifies a time with heavy traffic.
The background traffic is initialized using the traffic volume measured at this location and time, which results in a traffic jam.
In (d), the buildings are part of the world state, so the ego vehicle collides with the building when it drives off the road.
In (e), the request asks for the school-zone speed limit of 30\,km/h.
The ego vehicle stays below this limit and stops for a pedestrian at the crosswalk.

\paragrapht{Rendering at any time and from any vehicle.}
\cref{fig:supp_qual_cache} shows videos rendered with the Consensus Cache.
In (a), a request changes the scene: a truck catches fire, or it starts to snow.
The last frame of the first video is stored as the scene frame $K$.
After a skip of 10\,s in the first example and 15\,s in the second, a new video is generated with $K$, without generating the skipped frames.
The new video shows the later state of the same scene: the truck is burning in the first example, and snow covers the road in the second.
In (b), the same collision is rendered from two vehicles.
The view of the ego vehicle is generated with its first frame given.
The view of the lead vehicle has no first frame and uses the first frame of the ego camera as the scene frame $K$.
In both views, the other vehicle comes closer until the two collide, under the same weather and lighting.

\begin{table}[t]
    \caption{
        \textbf{Cross-view object warping on nuScenes-Ref-Bench.}
        Object-warp sources are restricted to non-front cameras, while the generated view is the front camera.
        Metrics are computed within the bounding boxes of vehicles receiving cross-view object warping but not visible at the start of the video, using identical regions for both variants.
    }
    \vspace{-15pt}
    \begin{center}
		\resizebox{\columnwidth}{!}{
			\setlength{\tabcolsep}{10pt}
	        \begin{tabular}{l | ccc}
	            \toprule
	            Variant & mPSNR$\uparrow$ & mSSIM$\uparrow$ & mLPIPS$\downarrow$ \\
	            \midrule
	            \ours (full)       & $\mathbf{17.00}$ & $\mathbf{0.502}$ & $\mathbf{0.432}$ \\ [1pt]
	            w/o object warp    & $16.39$ & $0.491$ & $0.452$ \\ [1pt]
	            \bottomrule
	        \end{tabular}
	    }
	        \label{tab:abl_sideview}
    \end{center}
    \vspace{-15pt}
\end{table}

\begin{figure*}[t]
    \centering
    \includegraphics[width=\linewidth]{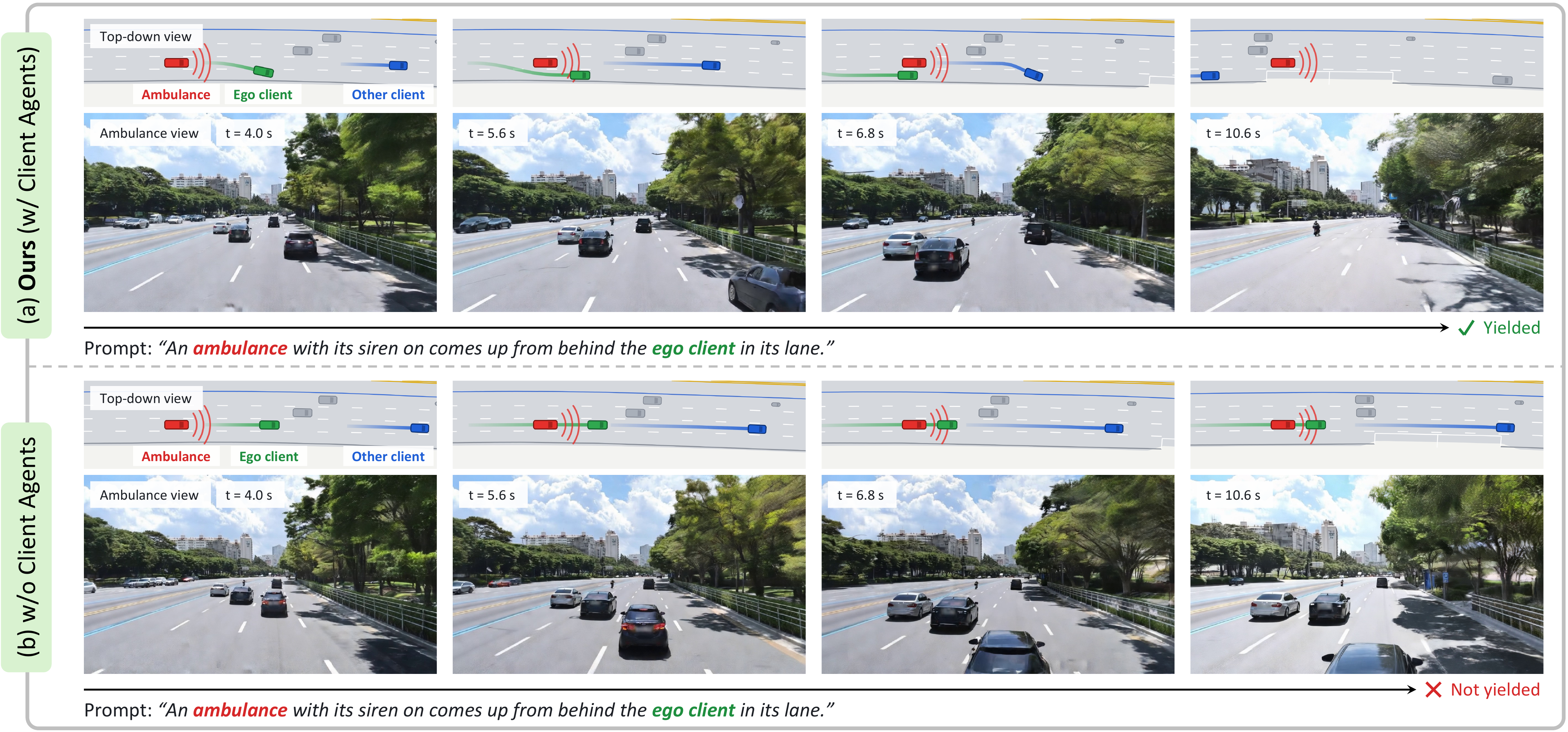}
    \caption{
        \textbf{Effect of client agents.}
        An ambulance with its siren on approaches the ego vehicle from behind, and both videos are rendered from the ambulance.
        (a) With client agents, the vehicles ahead change lanes and the ambulance overtakes them.
        (b) Without client agents, the vehicles stay in their lane and the ambulance stays behind them.
    }
    \label{fig:supp_client_ablation}
\end{figure*}

\subsection{Additional analysis}
\label{sec:supp_results_analysis}

\paragrapht{Cross-view object warping.}
For comparison with ground-truth videos, the ablation in \cref{sec:4.2_nusc} takes the object-warp sources from the target camera.
Here we evaluate appearance consistency across views while generating front-camera videos.
For each scene in nuScenes-Ref-Bench, we take the object-warp sources only from the non-front cameras, and no front view is used as a source.
The sources may include views from other cameras at the time of the generated frames, which lets us measure the contribution of object warping under cross-view conditioning.
All other conditions are the same as in \cref{tab:abl_nuscenes_val30}.
We compare this variant with the variant without object warping, using the same checkpoint and the same seeds.
We evaluate the vehicles whose appearance is provided by cross-view object warping and that are not visible at the start of the video.
In each generated frame, the evaluation region is given by the ground-truth 2D bounding boxes of these vehicles, and we keep only the boxes covered by object warping.
Within this region, we compute masked PSNR (mPSNR), SSIM (mSSIM), and LPIPS (mLPIPS) against the ground truth, and both variants use the same regions.
In \cref{tab:abl_sideview}, cross-view object warping improves all three metrics on these vehicles.
Of the 29 scenes that contain such vehicles, mPSNR increases in 24, mSSIM increases in 23, and mLPIPS decreases in 27.
This shows that object warping transfers the appearance of a vehicle from other views to the generated view, which improves appearance consistency across views.

\paragrapht{Effect of client agents.}
\cref{fig:supp_client_ablation} compares the simulation with and without client agents for the same request.
An ambulance with its siren on approaches the ego vehicle from behind in the same lane.
Both videos are rendered from the ambulance.
Without client agents, every vehicle that the program does not control follows the driving rules alone.
The driving rules do not react to a siren, so the ego vehicle and the vehicle ahead of it stay in their lane, and the ambulance stays behind them.
With client agents, the ego vehicle receives the siren as a non-visual cue and changes to the next lane.
The vehicle ahead of it then changes lanes as well, and the ambulance overtakes both.
The request does not ask any vehicle to yield.
The client agents choose to yield from what they observe.

\begin{table}[t]
    \caption{
        \textbf{Number of self-feedback rounds on Seoul-Request-Bench.}
        Each row sets the maximum number of self-feedback rounds of the server agent, and \ours uses five.
    }\vspace{-15pt}
    \begin{center}
        \resizebox{\columnwidth}{!}{
            \centering
            \setlength{\tabcolsep}{8pt}
            \begin{tabular}{l | ccc}
                \toprule
                Max. rounds   & D1 Event$\uparrow$   & D2 Causal$\uparrow$   & D3 Physical$\uparrow$  \\ [1pt]
                \midrule
                0 (w/o self-feedback)       & $0.647$ & $0.644$ & $0.517$ \\ [1pt]
                1                           & $0.707$ & $0.700$ & $0.573$ \\ [1pt]
                2                           & $0.738$ & $0.727$ & $0.601$ \\ [1pt]
                3                           & $0.754$ & $0.744$ & $0.616$ \\ [1pt]
                4                           & $0.764$ & $0.756$ & $0.631$ \\ [1pt]
                5 (\ours)                   & $\mathbf{0.781}$ & $\mathbf{0.762}$ & $\mathbf{0.633}$ \\ [1pt]
                6                           & $0.778$ & $0.756$ & $0.629$ \\ [1pt]
                7                           & $0.777$ & $0.751$ & $0.628$ \\ [1pt]
                8                           & $0.777$ & $0.753$ & $0.625$ \\ [1pt]
                9                           & $0.775$ & $0.748$ & $0.628$ \\ [1pt]
                \bottomrule
            \end{tabular}
        }
        \label{tab:supp_feedback}
    \end{center}
    \vspace{-10pt}
\end{table}

\paragrapht{Number of self-feedback rounds.}
\cref{tab:supp_feedback} varies the maximum number of self-feedback rounds of the server agent on Seoul-Request-Bench.
In each round, the server agent reads the text report of the last run and revises the program if the requested event did not happen.
With zero rounds, each program is executed only once, which is the variant without self-feedback in \cref{tab:seoul_agent}.
The scores in all three dimensions increase with every additional round up to five.
Over these five rounds, D1 rises from 0.647 to 0.781, D2 from 0.644 to 0.762, and D3 from 0.517 to 0.633.
The first round gives the largest gain in all three dimensions.
From six to nine rounds, the scores stay at about the same level and do not exceed those of five rounds.
The difference is at most 0.014.
We therefore use five rounds in \ours.

\section{Discussion}
\label{sec:supp_discussion}

\subsection{Limitations}
\label{sec:supp_limitation}
\ours grounds both the streets and the traffic of a city, so it requires data of that city for both.
The traffic simulation is built from lane-level road maps, signal data, and traffic measurements: the lane graph comes from the lane-level road maps, the signal states are set from the signal data, and the background traffic is initialized using the traffic measurements.
The generator requires street-view images captured near the route of every video, from which the warped street video and the references are obtained.
Seoul provides the maps, signal data, and traffic measurements as public data, but such data are not available for every city, and a street without nearby street-view images cannot be rendered as the real street.
Building the simulation from maps without lane-level details, or rendering a street without street-view images captured near it, is left for future work.
In some videos, the generator also renders a vehicle that has no 3D box in the abstract state $A_q$, and such a vehicle can appear or disappear abruptly.
We attribute this to the 3D boxes of the Seoul driving videos, which are detected by WildDet3D~\cite{wilddet3d}.
The detections miss some vehicles and include some boxes without a vehicle, and the generator is trained on these errors.
More accurate 3D boxes for these videos would reduce this problem.

\subsection{Societal impact}
\label{sec:supp_societal}
A what-if question about traffic is about a specific place: which lane to close for construction, or how drivers on a given street would make way for an approaching ambulance.
Roads, signals, and demand differ across cities and streets, so an answer simulated in an imagined place does not apply to a real one, and events such as collisions cannot be tested on real roads.
By grounding both the streets and the traffic of a real city, \ours lets users simulate such events at the real location and observe them as video before a lane is closed or an ambulance is dispatched.
However, \ours can also generate a visually plausible video of an event that never happened on a real street, and such a video could be presented as real.
Generated videos should therefore be marked as simulated.
Street-view images also show real pedestrians and vehicles.
The street-view images that we use come from the dataset of Seoul World Model~\cite{swm}, in which pedestrian faces and license plates are blurred.

\end{document}